%% file: main.tex
\pdfoutput=1
\documentclass{article}
\usepackage{iclr2027_conference,times}
\usepackage[T1]{fontenc}
\usepackage[utf8]{inputenc}
\usepackage{amsmath,amssymb}
\usepackage{graphicx,booktabs,tabularx,array}
\usepackage{xcolor,colortbl}
\definecolor{objectheader}{HTML}{E8F1FC}
\definecolor{partheader}{HTML}{E9F5EC}
\definecolor{relationheader}{HTML}{FCF1D9}
\definecolor{resourceheader}{HTML}{F0F1F3}
\usepackage{hyperref,url}
\hypersetup{hidelinks}

\title{PartGround: Benchmarking, Analyzing, and Improving VLM-Based 3D Generation}

\author{Peizhou Cao \\
Beihang University \\
Shanghai AI Laboratory \\
\And
Xinyu Lian \\
Fudan University \\
Shanghai AI Laboratory \\
\And
Weixin Li\thanks{Corresponding author.} \\
Beihang University
}

\iclrfinalcopy 
\begin{document}
\maketitle
\input{sections/teaser}

\begin{abstract}
\input{sections/abstract}
\end{abstract}
\begingroup
\raggedbottom
\input{sections/introduction}
\input{sections/related_work}
\input{sections/benchmark}
\input{sections/evaluation}
\input{sections/conclusion}
\clearpage
\endgroup
\input{sections/statements}
\bibliographystyle{iclr2027_conference}
\bibliography{references}
\clearpage
\appendix
\input{sections/appendix}

\end{document}

%% file: sections/teaser.tex
\noindent
\begin{minipage}{\textwidth}
\centering
\makeatletter
\def\@captype{figure}
\makeatother
\includegraphics[width=0.83\linewidth]{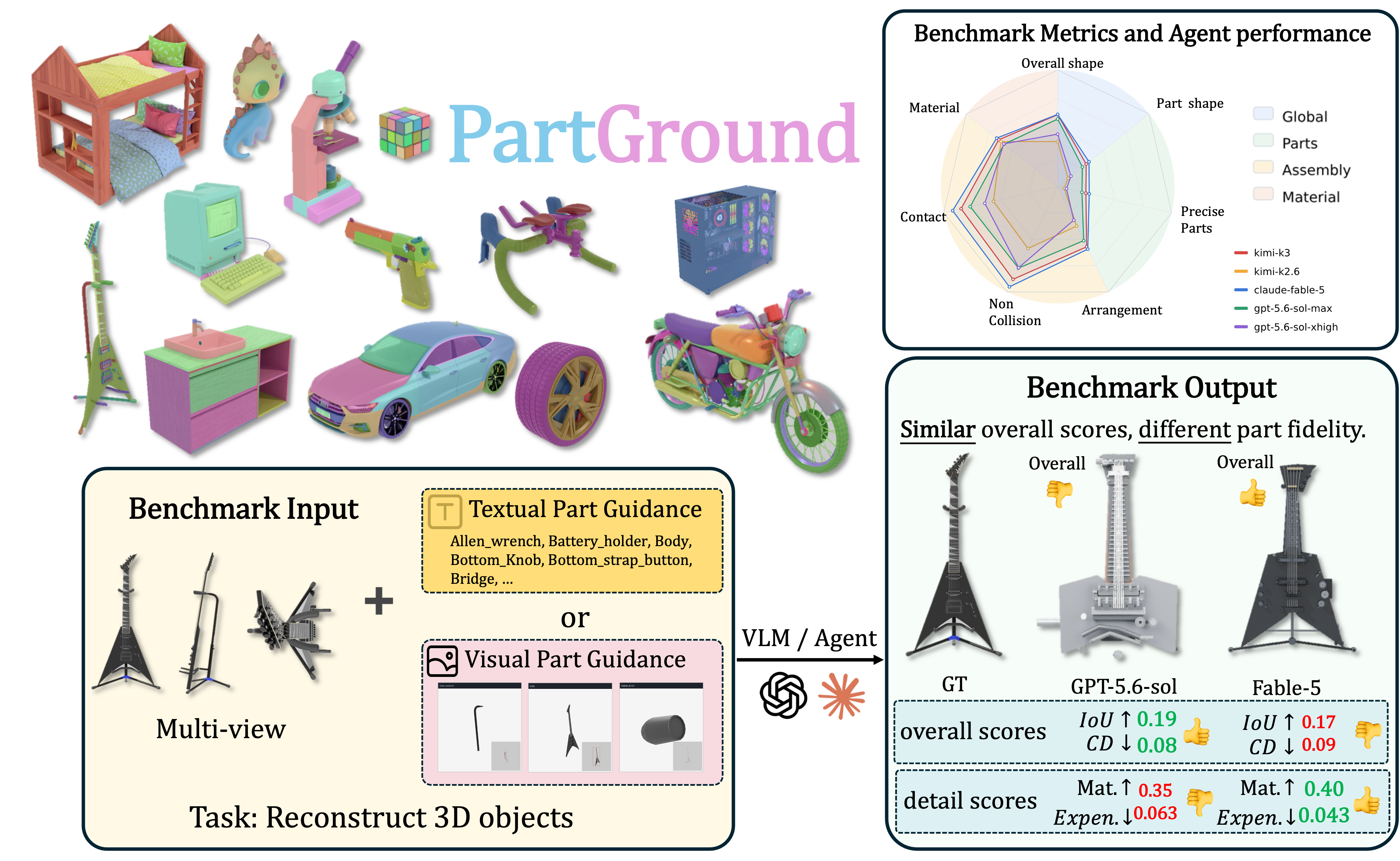}
\caption{\textbf{PartGround-Bench overview.}
Reference views and part guidance specify the asset to construct.
Evaluation compares the assembled output with an annotated reference, measuring overall geometry, designated components and their materials, and inter-part relationships.}
\label{fig:1}
\end{minipage}

%% file: sections/abstract.tex
Vision-Language Models (VLMs) can generate editable 3D assets through code, complementing diffusion-based methods.
Whole-object similarity alone cannot establish component, material, and relational fidelity in an assembled asset.
To address this evaluation need, we introduce PartGround-Bench for reconstruction from reference images and supplied part specifications, with 1,195 manually annotated objects selected from 82,717 Blendkit models across 12 category groups.
Supplying the target part decomposition decouples open-ended segmentation ambiguity from 3D construction and spatial assembly: fixed part correspondences and shared whole-object alignment enable direct scoring of overall shape, part geometry and completeness, per-part materials, and spatial relationships, preserving placement errors.
We evaluate nine single-call configurations on the full benchmark and five agent configurations on a subset.
Under Visual Part Guidance, two agents achieve similar mean IoU (0.370 and 0.372) but different mean Part-F1 (0.149 and 0.168).
Higher reasoning effort accompanies better single-call geometry scores, without uniformly improving materials or reducing inter-part penetration.
We further evaluate a reusable multi-agent modeling skill with shared planning and independent review, improving overall and part geometry, layout, and contact consistency across three agent configurations.
For Kimi-K3 (max) under Visual Part Guidance, our relative gains are 5.9\% in whole-object IoU, 17.4\% in Part-F1, 3.2\% in layout \(\Delta\mathrm{AUC}\), and 4.7\% in ContactF-AUC, demonstrating the effectiveness of our multi-agent modeling skill in improving geometric and relational fidelity.

%% file: sections/introduction.tex
\section{Introduction}
Diffusion-based methods synthesize 3D geometry and appearance from text or images using learned visual priors \citep{poole2023dreamfusion,lin2023magic3d,shi2024mvdream,xu2024instantmesh}, while Vision-Language Models (VLMs) offer a complementary route by translating references into executable modeling programs \citep{huang2024blenderalchemy,he2026thinking}.
Programs can expose named components, dimensions, and spatial relationships for targeted edits \citep{jones2020shapeassembly,lin2026procedura}.
We ask: \emph{given reference images and specified parts, how faithfully can VLMs realize those components together as a complete 3D asset?}
This requires their geometry, materials, and arrangement to agree with the reference.

A generated object may resemble the reference overall while omitting a small component, distorting its geometry, or placing it incorrectly.
Benchmarks measure overall agreement through IoU, Chamfer distance, photometric error, and feature similarity \citep{gu2025blendergym,gao2026_3dcodebench,yang2026p3dbench}.
Assessing part-structured assets therefore requires checking the specified components, their materials, and their relationships alongside overall shape (Figure~\ref{fig:1}).

Existing part-aware benchmarks already evaluate structure, with differing targets and scoring rules.
Hi3DEval predicts object, part, and material quality with learned evaluators \citep{zhang2025hi3deval}.
P3D-Bench supplies part descriptions for assembly generation and combines geometric, structural, and part-shape assessment \citep{yang2026p3dbench}.
Its part scores use model-assisted decomposition, geometric matching, and independent pose alignment to isolate shape recovery; global metrics and a learned judge also assess the assembled result.
PartGround asks whether each specified component is faithfully realized at its intended position in the completed asset.
Fixed semantic correspondences and a shared whole-object alignment retain both shape and placement errors in part scores.
By supplying a pre-existing part inventory alongside textual hints or rendered part views, this controlled setup removes open-ended decomposition ambiguity to provide a controlled diagnostic setting for 3D geometric parameterization and cross-part coordinate grounding, while matching specification-driven modeling workflows.

In this paper, we introduce \textbf{PartGround-Bench}, comprising 1,195 manually annotated objects selected from 82,717 Blendkit models across 12 category groups.
Tasks provide overall views and textual or visual part guidance, while source scenes remain hidden for evaluation.
Equal part weighting and completeness measurements give small components an explicit contribution.
Separate scores assess overall geometry, part geometry and material attributes, as well as inter-part layout, excess penetration, and contact consistency directly against the annotated scenes.

Our experiments find different part fidelity despite similar aggregate whole-object scores.
We evaluate nine single-call configurations on all 1,195 objects and five agent configurations on a 185-object subset to limit the cost of iterative modeling.
Under Visual Part Guidance, Kimi-K3 (max) and Claude-Fable-5 (high) achieve nearly identical mean IoU (0.370 and 0.372, respectively), yet different mean Part-F1 (0.149 and 0.168, respectively), as shown in Table~\ref{tab:main-results}.
High execution success and coverage of supplied part names also coexist with low Part-F1.
Higher reasoning effort accompanies better single-call geometry scores, but material fidelity and excess penetration do not improve uniformly.
Together, these findings show that successful execution and improved geometry do not ensure faithful components, materials, and assembly.

We use PartGround-Bench to evaluate a reusable multi-agent modeling skill that combines shared planning and independent review.
Under Visual Part Guidance, all three evaluated agent configurations improve overall and part geometry, layout, and contact consistency.
Kimi-K3 (max) gains 17.4\% in Part-F1 and 4.7\% in ContactF-AUC relative to its baseline.
Higher resource use and model-specific material and penetration tradeoffs accompany these gains, as shown in Table~\ref{tab:skill-results}.

Our contributions are threefold:

\textbf{A benchmark for part-structured 3D asset reconstruction.}
We introduce 1,195 manually annotated objects across 12 category groups, with textual and visual part guidance for single-call and agent evaluation.
Each task links the supplied references and part specifications to a hidden source scene for direct assessment of the generated asset.

\textbf{Evaluation of component fidelity within the assembled asset.}
We score specified parts under fixed semantic correspondences and a shared whole-object alignment, retaining both shape and placement errors and complementing geometry with per-part material and inter-part relation measurements.

\textbf{Empirical analysis and a reusable modeling skill.}
We characterize component fidelity across model, reasoning, and guidance settings, then evaluate coordinated part construction, reporting geometric and relational gains while quantifying resource costs as well as material and penetration tradeoffs.

%% file: sections/related_work.tex
\section{Related Work}

\subsection{3D Object Generation}

Learned generative priors support text- and image-conditioned 3D asset creation through diffusion-guided optimization \citep{poole2023dreamfusion,lin2023magic3d}, multi-view synthesis and reconstruction \citep{shi2024mvdream,xu2024instantmesh}, or native 3D latent models \citep{xiang2025trellis}.
Part-aware methods produce structured assets through image-conditioned reconstruction \citep{liu2024part123,chen2025partgen}, amodal completion \citep{yang2026holopart}, and compositional mesh generation \citep{lin2025partcrafter}.

Language-driven procedural modeling represents assets as executable programs.
3D-GPT and SceneCraft generate procedural instructions or Blender code \citep{sun2023_3dgpt,hu2024scenecraft}, while BlenderAlchemy and Thinking in Blender incorporate visual references and rendered feedback \citep{huang2024blenderalchemy,he2026thinking}.
Procedura organizes named parts and their connections with geometric checks and visual review \citep{lin2026procedura}.

The two routes differ in representation and geometric control.
Diffusion priors support detailed geometry and appearance \citep{lin2023magic3d,huang2024humannorm}, while procedural programs provide \emph{parametric editability} of component dimensions and spatial relations \citep{he2026thinking,lin2026procedura}.
Primitive-based modeling and constructive solid geometry (CSG) represent organic, freeform surfaces less naturally \citep{lin2026procedura}; richer operations extend this range, as illustrated by MeshCoder's point-cloud reconstruction using sweeps and Boolean operations \citep{dai2025meshcoder}.

\subsection{Evaluation of 3D Generation and Modeling}

Geometric and rendered-view comparisons measure overall fidelity through shape distances, occupancy overlap, photometric error, and feature similarity, as in BlenderGym and 3DCodeBench \citep{gu2025blendergym,gao2026_3dcodebench}.
For text-conditioned generation, T$^3$Bench combines rendered-view quality and consistency with caption-based prompt-alignment assessment \citep{he2023t3bench}.

Human and learned judgments assess perceptual quality beyond fixed similarity scores.
GPTEval3D uses VLM pairwise comparisons \citep{wu2024gpteval3d}, 3DGen-Bench learns evaluators from human preferences \citep{zhang2025_3dgenbench}, and 3D-DefectBench tests VLM judges against annotated defects \citep{zhao2026_3ddefectbench}.
Hi3DEval predicts object and material quality from video representations and part quality from 3D features \citep{zhang2025hi3deval}.

Structural evaluation examines parts and assembly.
Image-guided assembly evaluates supplied parts in predicted poses \citep{li2020partassembly}, CubePart tests mesh-conditioned decomposition \citep{zhu2026cubepart}, and PartCrafter measures whole-object reconstruction and inter-part overlap \citep{lin2025partcrafter}.
P3D-Bench evaluates parametric assemblies through global geometry, topology, learned judgments, and part-shape matching \citep{yang2026p3dbench}.

Executability and engineering assessments test whether programs run and outputs satisfy functional requirements.
3DCodeBench and P3D-Bench check code or generation validity \citep{gao2026_3dcodebench,yang2026p3dbench}, while CADEngBench evaluates parametric design, editing, assembly reasoning, and physics simulation \citep{singh2026cadengbench}.

These benchmarks establish component and structural evaluation, but their task assumptions and scoring rules answer different questions.
Supplied-part assembly and mesh-conditioned decomposition start from geometry that image-conditioned construction must generate.
Hi3DEval evaluates unsegmented generated meshes without 3D ground truth by partitioning surfaces into class-agnostic clusters with PartField and predicting perceptual part, object, and material scores through learned 3D and video neural regressors \citep{zhang2025hi3deval}, which cannot deterministically isolate per-part dimensional errors, PBR attribute deviations, or physical interpenetration.
On its multi-part CAD subset, P3D-Bench prompts an external MLLM (Claude Opus 4.6) to split monolithic generated code into sub-parts post hoc (filtering failed decompositions via a fidelity gate), collapses repeated parts via geometric fingerprints, and scores matched pairs after independently translating each predicted part to the ground-truth centroid and searching over 24 cubic rotations \citep{yang2026p3dbench}; this per-part pose realignment isolates local shape recovery by removing translation offsets and \(90^\circ\) orientation errors from part scores.
PartGround-Bench instead requires explicitly named components and scores them deterministically against human-verified 3D reference scenes as realized in the complete reference asset.
Fixed semantic correspondences and one globally shared whole-object alignment preserve both shape and placement errors, while equal part weighting and completeness scores give small components an explicit contribution.
Matched-part material comparisons and reference-relative layout, penetration, and contact measurements further describe how the specified asset has been reproduced.

%% file: sections/benchmark.tex
\section{PartGround-Bench}
\label{sec:benchmark}

PartGround-Bench evaluates how faithfully models reconstruct complete reference assets, including their specified components, materials, and spatial relationships.
Data construction filters and orients source assets, annotates their parts, and produces visual inputs linked to hidden reference scenes, enabling direct comparison of generated objects and their designated components.

\subsection{Dataset Curation and Annotation}
\label{sec:benchmark-data}

Preprocessing selects single-object assets with usable parts from 82,717 Blendkit models.
VLM-assisted inspection of rendered views excludes scenes and multi-object collections.
We require at least two geometric parts after removing rig controls, excluding single-mesh assets and rigged assets with fewer than two remaining parts.
Scattered components that do not form one assembled target and reference-rendering timeouts also lead to exclusion.
Category and part-count sampling cover object types and structural scales.
Retained objects are oriented upright along \(+Z\) and facing \(+X\).

Manual annotation assigns unique, descriptive part names by inspecting each existing component in isolation and within the complete object.
VLM-assisted names are verified by humans, written back to the scene, and recorded with material and dimension information, while all reference 3D meshes, part boundaries, and material values are preserved directly from the human-authored source assets without VLM modification, and contact graphs are computed deterministically from the processed source geometry.
Repeated components may be annotated individually or as groups; completeness follows each asset's annotated units.

\begin{figure}[htbp]
\centering
\includegraphics[width=\linewidth]{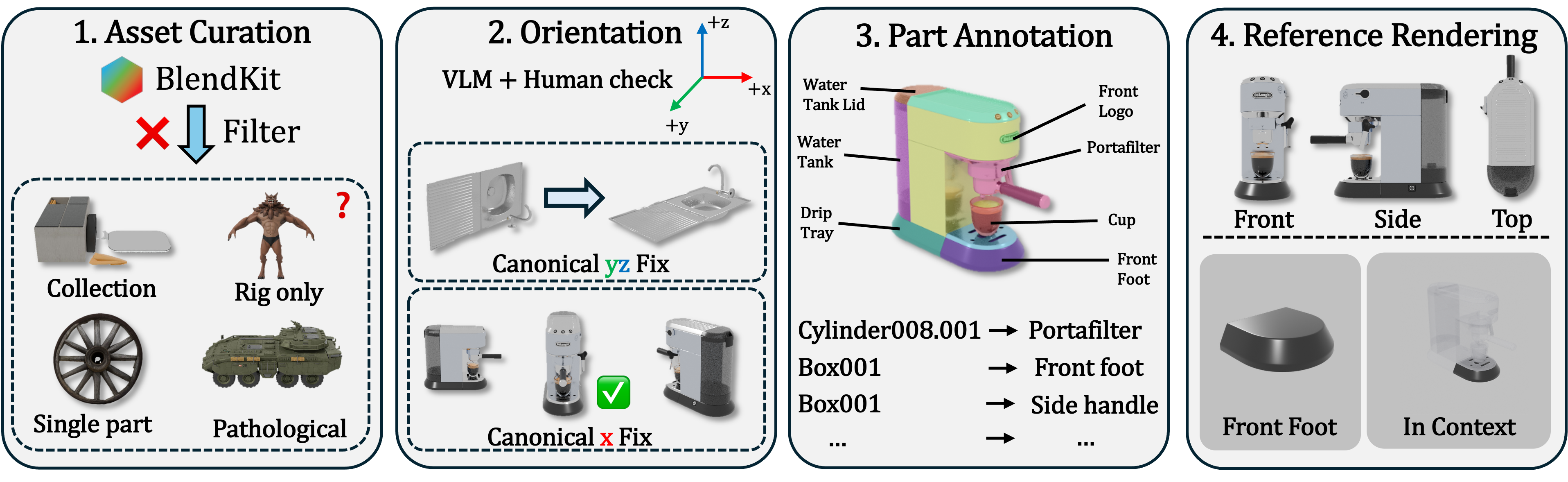}
\caption{\textbf{Data construction pipeline of PartGround-Bench.}
Assets are filtered, oriented, semantically annotated, and rendered to produce overall and part-level reference views.}
\label{fig:2}
\end{figure}

Benchmark construction produces visual inputs and hidden evaluation references from the annotated scenes.
Each task has front, side, and top views, plus named part close-ups with whole-object context insets highlighting their locations.
Assets with blank, poorly framed, misoriented, or distorted renders are corrected or excluded after quality checks.
Scene export produces a reference manifest of part identities, geometric bounds, material attributes, and contact edges, checked for consistency between the part inventory and exported geometry.
The resulting 1,195 manually annotated objects span 12 category groups.
The pipeline is summarized in Figure~\ref{fig:2}.

\subsection{Task Setup and Evaluation Protocol}
\label{sec:benchmark-protocol}

Two execution tracks assess direct generation and iterative modeling under the same reconstruction requirements and scoring rules.
The \textit{single-call VLM} track generates a program in one invocation, then executes it without further model revision; the \textit{agent} track allows code execution, inspection of outputs and renders, and revision within a specified budget.
Single-call evaluation covers all 1,195 objects, while agent evaluation uses a 185-object subset because of its higher cost (Section~\ref{sec:evaluation}).
Both require a Blender scene with a separate mesh object for each specified part, using its assigned name; source scenes and reference geometry remain hidden.

Two part-guidance settings support construction and assembly from a supplied decomposition in either execution track.
Both provide three overall views and semantic part names.
\textit{Textual Part Guidance} adds material and approximate dimension hints for planning component geometry, appearance, and proportions.
\textit{Visual Part Guidance} instead adds named part close-ups and whole-object context views, revealing local shape and appearance alongside component locations.
It provides no textual material or dimension hints.
Providing this pre-existing part decomposition and part-level evidence serves two purposes: it reflects specification-driven modeling briefs (such as engineering bills of materials and component callout sheets), and it isolates 3D geometric construction and spatial assembly from open-ended part-discovery ambiguity.

Evaluation fixes part identity and preserves assembled placement.
Names determine the correspondences specified by the task, rather than selecting pairs to maximize geometric similarity.
After scale normalization, we align the complete prediction to the reference and apply the same transformation to every part.
Global and part-level scores use this shared frame, reducing global pose and scale discrepancies while preserving internal proportions and spatial relationships.
No part is independently translated, rotated, or rescaled; a correctly shaped but misplaced component therefore loses overlap credit because its placement in the complete asset remains incorrect.

We report object, part, and inter-part scores for the completed scene to expose errors that whole-object similarity can obscure.
These levels cover overall geometry; component completeness, geometry in assembled positions, and matched-part material fidelity; and relative layout, excess penetration, and contact consistency.
We average valid task scores, except for Chamfer distance, summarized by its median.
Section~\ref{sec:benchmark-metrics} defines the metrics, with implementation details in Appendix~A.

\subsection{Evaluation Metrics}
\label{sec:benchmark-metrics}

Let \(N_P\) and \(N_G\) count predicted and reference parts, with \(k\) name-matched pairs \(\{(\widetilde P_a,G_a)\}_{a=1}^{k}\).
All geometry and relationship metrics use the shared alignment from Section~\ref{sec:benchmark-protocol}: \(\widetilde P_a=T(P_a)\), with one whole-object transformation \(T\).

\paragraph{Whole-object geometry.}
Chamfer distance measures surface agreement and IoU compares voxel occupancy from dilated surface samples.
Both use the union of all components, including unmatched predictions, without giving each designated part an equal contribution.

\paragraph{Part geometry and completeness.}
Part metrics jointly assess component shape and placement in the assembled object.
Writing \(v_a\) for the in-situ IoU of matched pair \((\widetilde P_a,G_a)\), mean part overlap (SQ) and Part-F1 are
\begin{equation}
\label{eq:part-fidelity}
\operatorname{SQ}=\frac{1}{k}\sum_{a=1}^{k}v_a,
\qquad
\operatorname{PartF1}(\tau)=
\frac{2\sum_{a=1}^{k}\mathbf{1}[v_a\geq\tau]}{N_P+N_G}.
\end{equation}
SQ weights matched parts equally; Part-F1 also penalizes missing, extra, and below-threshold parts.
Both scores are zero when \(k=0\); we report Part-F1 at \(\tau=0.5\).

\paragraph{Part material fidelity.}
Material fidelity compares representative base color, roughness, and metallicity.
For matched pairs \(\mathcal M_{\mathrm{mat}}\subseteq\{1,\ldots,k\}\) with all three attributes available on both sides, let \(e_c^a\), \(e_r^a\), and \(e_\mu^a\) denote their normalized discrepancies (Appendix~\ref{sec:appendix-material}).
We compute
\begin{equation}
\label{eq:part-material}
B_{\mathrm{material}}
=\frac{1}{|\mathcal M_{\mathrm{mat}}|}
\sum_{a\in\mathcal M_{\mathrm{mat}}}
\left(1-0.5e_c^a-0.3e_r^a-0.2e_\mu^a\right).
\end{equation}
Valid parts contribute equally; tasks without valid pairs have an undefined score.
This direct comparison of material attributes and texture summaries uses no learned image judge; it does not measure spatial texture patterns or overall perceptual quality.

\paragraph{Relative layout.}
Relative layout compares pairwise center offsets, size ratios, and orientations through errors \(e_t^{ab}\), \(e_s^{ab}\), and \(e_R^{ab}\) over \(\mathcal E=\{(a,b):1\leq a<b\leq k\}\) (Appendix~\ref{sec:appendix-layout}).
Orientation estimates quantify discrepancies without repositioning parts for IoU scoring.
Translation and scale use \(\mathcal E_t=\mathcal E_s=\mathcal E\); rotation uses \(\mathcal E_R\subseteq\mathcal E\), excluding pairs with unstable orientation estimates.
Writing \([x]_+=\max(0,x)\) and \(\mathcal Q=\{q\in\{t,s,R\}:|\mathcal E_q|>0\}\), we define
\begin{equation}
\label{eq:layout-auc}
\Delta\mathrm{AUC}=
\frac{1}{|\mathcal Q|}\sum_{q\in\mathcal Q}
\frac{1}{|\mathcal E_q|}\sum_{(a,b)\in\mathcal E_q}
\left[1-\frac{e_q^{ab}}{h_q}\right]_+,
\quad
(h_t,h_s,h_R)=(0.1,\ln 1.5,20^\circ).
\end{equation}
Each component is the normalized area under the empirical cumulative distribution of errors up to \(h_q\); higher is better, and the score is undefined for \(k<2\).
Deformation can alter centers, sizes, and orientations, so layout does not fully separate shape from placement errors.

\paragraph{Excess interpenetration.}
Excess penetration penalizes overlap beyond that already present in the reference assembly.
Let \(\rho_{ab}^X\) denote the intersection of two parts' filled voxel occupancies in scene \(X\in\{P,G\}\), normalized by the smaller occupancy (Appendix~\ref{sec:appendix-penetration}).
We average the excess over all matched-part pairs:
\begin{equation}
\label{eq:excess-penetration}
\operatorname{ExPen}
=\frac{1}{|\mathcal E|}\sum_{(a,b)\in\mathcal E}
\left[\rho_{ab}^{P}-\rho_{ab}^{G}-\epsilon\right]_+,
\qquad \epsilon=0.005.
\end{equation}
Lower is better; reference intersections are unpenalized.
The score is undefined for \(k<2\) and excludes unmatched parts, so it is read alongside Part-F1.

\paragraph{Contact consistency.}
ContactF-AUC compares predicted and reference contact graphs constructed with identical 1,500-point deterministic area-weighted surface sampling across three distance thresholds \(\eta D\) for \(\eta\in\{0.0025,0.005,0.01\}\) (Appendix~\ref{sec:appendix-contact}).
Relational scores measure geometric arrangement and connections, not load bearing, stability, or functional correctness.

%% file: sections/evaluation.tex
\section{Evaluation on PartGround}
\label{sec:evaluation}

\subsection{Evaluation Setup}
\label{sec:evaluation-setup}

We evaluate fidelity to reference assets in the \textit{single-call VLM track} on all 1,195 objects with nine GPT-5.5 and GPT-5.6-Sol reasoning configurations (Table~\ref{tab:main-results}).
Repeated calls, execution, and visual feedback make agent evaluation more costly, motivating a 185-object subset.
We sample across the named categories in Table~\ref{tab:category-results}, grouping unlisted types as \textit{Other} to complete the subset.

The five agent configurations in Table~\ref{tab:main-results} use Kimi Code, Claude Code, or Codex CLI for their respective model families.
Each completes all 185 tasks under both guidance settings from Section~\ref{sec:benchmark-protocol}.
Runs allow one visual self-check and one correction within two hours, without an explicit token cap.
Appendix~\ref{sec:appendix-execution} gives execution and prompt details.

Execution success is reported separately from quality, which uses valid scores from successful outputs.
We report task-level means except for median CD in metres, with scores and guidance differences rounded to three decimals.
Comparisons use the stated per-task limits, without matching actual runtime or token use.
Different object sets, tools, and reasoning settings preclude a controlled cross-track comparison.
Appendix~\ref{sec:appendix-agent-diagnostics} reports name recall and RQ/PQ diagnostics.

\subsection{Main Results}
\label{sec:evaluation-main}

\input{table/main_results}

\textbf{Similar mean whole-object scores can mask differences in part fidelity.}
Under Visual Part Guidance, Kimi-K3 (max) and Claude-Fable-5 (high) have nearly identical mean IoU (0.370 and 0.372), yet differ in mean Part-F1 (0.149 and 0.168) and SQ (0.187 and 0.207; Table~\ref{tab:main-results}).
Median CD favors Kimi-K3 (0.069 versus 0.071), reversing the part-level ranking.
These model-level summaries show that similar aggregate geometry can accompany different fidelity of designated components, scored in their assembled positions.

\textbf{Successful execution and naming do not ensure faithful parts.}
Single-call execution succeeds on 94.2--97.8\% of tasks, yet mean Part-F1@0.5 ranges from 0.060 to 0.183.
On the separate agent subset, every run executes successfully and name recall reaches 0.982--0.986, but Part-F1 remains 0.021--0.168 (Appendix~\ref{sec:appendix-agent-diagnostics}).
Since names are supplied as input, recall indicates that requested components are instantiated, not independently recognized.
Low Part-F1 despite high recall indicates that instantiating the requested inventory leaves substantial errors in component geometry or placement.

\textbf{Geometric gains with higher reasoning effort do not ensure better assembly.}
Across both single-call model families and both guidance settings, IoU, SQ, and Part-F1 increase monotonically with reasoning effort, while median CD decreases or remains unchanged.
For GPT-5.6-Sol under Visual guidance, moving from high to max effort raises Part-F1 from 0.113 to 0.183 and lowers CD from 0.071 to 0.055.
However, ExPen rises from 0.047 to 0.064: stronger geometric agreement coexists with more inter-part overlap beyond that present in the reference.
Better agreement with reference parts therefore does not ensure faithful relationships in the assembled asset.

\textbf{Material fidelity follows a different trend from geometry.}
In the single-call GPT-5.5 sweep under Textual guidance, Part-F1 rises from 0.060 at low effort to 0.113 at xhigh, while the material score falls from 0.391 to 0.367.
These scores compare matched-part color, roughness, and metallicity, rather than complete texture appearance.
Improved component geometry therefore does not imply more faithful material attributes.

\input{table/category_results}

\textbf{Object categories reveal distinct difficulties and model strengths.}
Under Visual Part Guidance, all five agents attain their highest category-level Part-F1 on furniture or architectural components (Table~\ref{tab:category-results}).
Animals average fewer annotated parts than furniture (7.4 versus 9.6), yet score lower for every agent (Part-F1 of 0.000--0.061), showing that part count alone does not explain reconstruction difficulty.
Model rankings also vary: Kimi-K3 (max) leads Claude-Fable-5 (high) on electronics and appliances in Part-F1 (0.113 versus 0.065) and IoU (0.393 versus 0.317), whereas Claude leads on vehicles (Part-F1: 0.130 versus 0.071; IoU: 0.399 versus 0.349).
Category-level evaluation thus reveals differences in model strengths that aggregate rankings conceal.

\subsection{Textual versus Visual Part Guidance}
\label{sec:evaluation-guidance}

We compare the two input settings from Section~\ref{sec:benchmark-protocol}, replacing textual material and dimension hints with part close-ups and contextual views.

\textbf{Visual guidance accompanies consistent agent gains in part fidelity.}
All five agents score higher in IoU, SQ, Part-F1, material fidelity, \(\Delta\mathrm{AUC}\), and ContactF with Visual than Textual guidance (Table~\ref{tab:main-results}).
Part-F1 gains range from +0.009 to +0.068; Kimi-K3 (max) has the largest layout and contact gains (+0.087 and +0.062).
Exceptions are slightly worse CD for GPT-5.6-Sol (max), 0.084 to 0.085, and unchanged ExPen for GPT-5.6-Sol (xhigh).

\textbf{Single-call part and layout scores respond differently.}
Visual guidance raises SQ in seven of nine single-call configurations, whereas Part-F1 rises in four, falls in four, and is unchanged in one.
Layout \(\Delta\mathrm{AUC}\) falls in all nine by 0.001--0.037.
For GPT-5.6-Sol (max), SQ rises from 0.245 to 0.307, while Part-F1 changes from 0.178 to 0.183 and \(\Delta\mathrm{AUC}\) from 0.383 to 0.382, separating average overlap gains from thresholded recovery and layout agreement.
Single-call quality averages use successful outputs, so differences in execution success can also change the set of tasks contributing to each mean.

\input{table/skill_results}
\subsection{Qualitative Analysis and Skill Evaluation}
\label{sec:evaluation-qualitative}
\label{sec:evaluation-collaboration}

\begin{figure}[htbp]
\centering
\includegraphics[width=\linewidth]{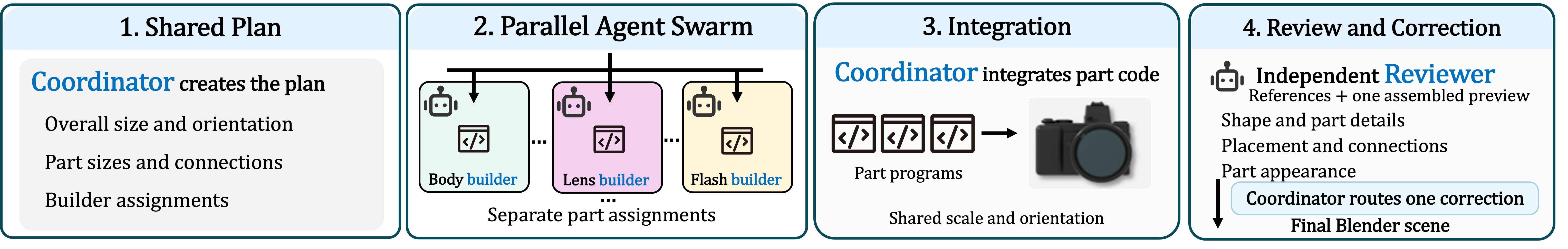}
\caption{\textbf{Multi-agent modeling workflow.}
The coordinator defines a shared plan, assigns part builders, and integrates their outputs.
An independent reviewer checks the assembled preview before one targeted correction.}
\label{fig:skill-workflow}
\end{figure}

\textbf{Multi-agent modeling skill.}
We evaluate a reusable Blender modeling skill (Figure~\ref{fig:skill-workflow}) as a diagnostic modeling method on PartGround-Bench, inspired by Procedura's structured construction and separate visual critic~\citep{lin2026procedura}.
A coordinator sets a shared plan, assigns disjoint part groups to builders, and integrates their geometry and materials in a common frame.
An independent reviewer inspects the assembly and proposes a targeted correction within the task's feedback budget.
Unlike Procedura's open-ended text-to-CSG pipeline---which invents part lists from a self-generated image, writes one part per LLM call with per-part multi-view re-rendering, enforces a closed library of 12 mechanical mates with a \(\geq 1\%\) span disconnected-component gate (\(N_{\mathrm{vis}}=0\)), and runs multi-round render-review loops followed by post-hoc 4-call painting---our skill preserves fixed target part identities, dispatches parallel part builders against versioned shared coordinate frames without per-part rendering, accommodates general 12-category assets with intentional clearances and multi-component parts via render-free programmatic checks, and restricts the entire team to a single whole-object blind review matching the baseline feedback budget.
Appendix~\ref{sec:appendix-skill} details the roles, handoffs, and budget controls.

\begin{figure}[htbp]
\includegraphics[width=\linewidth]{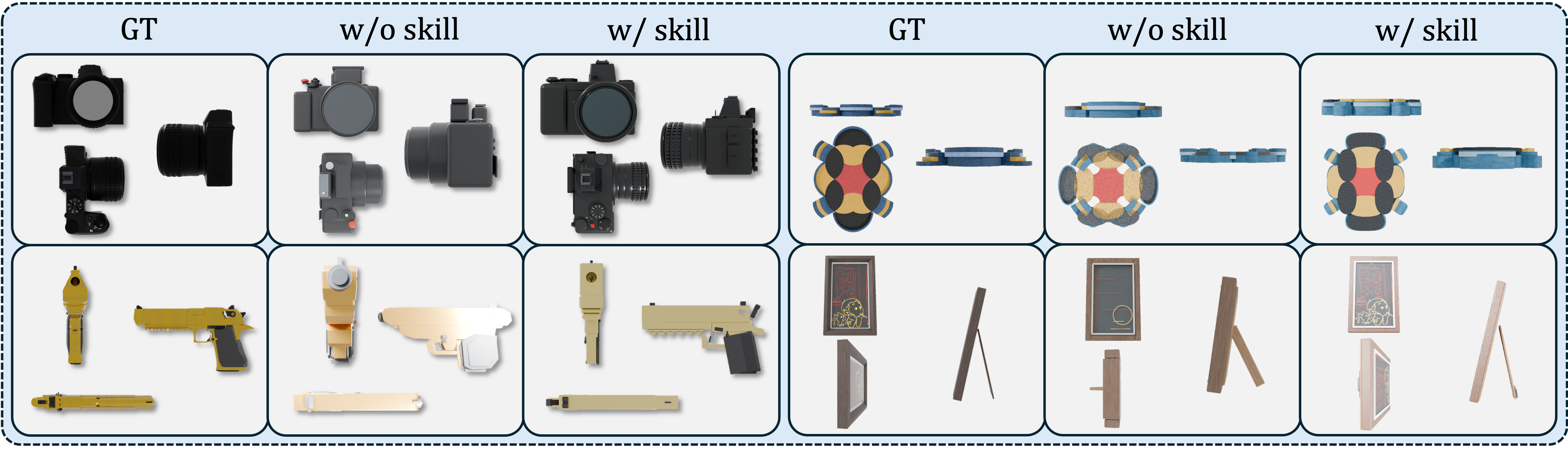}
\caption{\textbf{Qualitative skill comparison.}
Kimi-K3 (max) in Kimi Code, with and without the skill under Visual Part Guidance.}
\label{fig:skill-qualitative}
\end{figure}

\textbf{Qualitative comparison.}
Figure~\ref{fig:skill-qualitative} shows local improvements in four selected Kimi-K3 (max) examples.
With the skill, the camera gains lens-ring and top-control detail, and the pistol better matches the reference slide and grip.
The radial object has a more compact arrangement of repeated parts; the signboard better reproduces the face pattern and slender rear support.
Residual errors remain visible, including the lighter signboard frame and the pistol's inaccurate proportions and color.

\textbf{Evaluation across models and metrics.}
All three skill configurations improve IoU, SQ, Part-F1, \(\Delta\mathrm{AUC}\), and ContactF and lower median CD under Visual Part Guidance (Table~\ref{tab:skill-results}).
Part-F1 gains are +0.026 for Kimi-K3 (max), +0.003 for Claude-Fable-5 (high), and +0.002 for GPT-5.6-Sol (max), while symmetric ContactF gains reach +0.024, +0.030, and +0.028, respectively.
Under 10,000-resample paired bootstrap 95\% confidence intervals (Appendix~\ref{sec:appendix-skill}), Kimi-K3 improves significantly in Part-F1 (\(+0.026\ [+0.012,+0.040]\)), SQ (\(+0.024\ [+0.013,+0.035]\)), IoU (\(+0.022\ [+0.010,+0.034]\)), \(\Delta\mathrm{AUC}\) (\(+0.011\ [+0.001,+0.021]\)), and ContactF (\(+0.024\ [+0.011,+0.037]\)), and all three models improve significantly in ContactF, whereas the small Part-F1 changes for Claude (\(+0.003\ [-0.009,+0.015]\)) and GPT (\(+0.002\ [-0.011,+0.014]\)) span zero.
Material and penetration gains remain uneven: Claude's material score falls (0.452 to 0.450), while GPT's ExPen rises (0.054 to 0.063, \(+0.009\ [+0.002,+0.016]\)).

Across configurations, the skill adds 1.8--2.8 minutes and 85.2K--93.7K tokens per object.
For Kimi-K3, the largest relative Part-F1 gain (17.4\%) accompanies increases from 18.4 to 21.2 minutes and from 228.1K to 321.8K tokens.
To separate coordination from token budget, Appendix~\ref{sec:appendix-skill} evaluates extended single-agent controls (relaxing closed-loop self-revision up to 3 rounds to match mean tokens within \(<1\%\)) and component ablations: on Kimi-K3, the full workflow significantly outperforms the token-matched single-agent control (\(+0.022\ [+0.008,+0.036]\) in Part-F1, \(p=0.0031\)); on Claude-Fable-5 and GPT-5.6-Sol, parallel builder subcontracting lowers Part-F1 (\(-0.010\ [-0.019,-0.001]\)), whereas lightweight coordination (Shared Planning + Independent Review without parallel splitting) saves \(54\text{K}\)--\(60\text{K}\) tokens and attains the highest Part-F1 (\(0.181\) and \(0.146\)) and ContactF (\(0.586\) and \(0.493\)).

%% file: table/main_results.tex
\begin{table}[!t]
\centering
\caption{Single-call VLM results on 1,195 objects and agent results on the 185-object subset.
Exec. reports successful program execution; quality metrics use valid scores from successful outputs.
CD is the median in metres; other metrics are means.
Mat. is \(B_{\mathrm{material}}\), ContactF is symmetric ContactF-AUC, and Part-F1 uses IoU \(\geq 0.5\).
Best reconstruction scores within each track and setting are bold.}
\label{tab:main-results}
\small
\setlength{\tabcolsep}{1.5pt}
\renewcommand{\arraystretch}{1.0}
\begin{tabular}{@{}lcr@{\hspace{6pt}}cc@{\hspace{6pt}}ccc@{\hspace{6pt}}ccc@{}}
\toprule
\multicolumn{2}{c}{} & \multicolumn{1}{>{\columncolor{resourceheader}}c}{\textbf{Exec.}} & \multicolumn{2}{>{\columncolor{objectheader}}c}{\textbf{Object}} & \multicolumn{3}{>{\columncolor{partheader}}c}{\textbf{Part}} & \multicolumn{3}{>{\columncolor{relationheader}}c}{\textbf{Inter-part}} \\
\cmidrule(lr){3-3}\cmidrule(lr){4-5}\cmidrule(lr){6-8}\cmidrule(l){9-11}
Configuration & Setting & (\%) \(\uparrow\) & IoU \(\uparrow\) & CD \(\downarrow\) & SQ \(\uparrow\) & Part-F1 \(\uparrow\) & Mat. \(\uparrow\) & \(\Delta\mathrm{AUC}\) \(\uparrow\) & ExPen \(\downarrow\) & ContactF \(\uparrow\) \\
\midrule
\multicolumn{11}{@{}l}{\textit{Single-call VLM: full benchmark (1,195 objects)}} \\
GPT-5.5 (low) & Textual & 95.8 & 0.237 & 0.098 & 0.124 & 0.060 & \textbf{0.391} & 0.264 & 0.076 & 0.321 \\
GPT-5.5 (low) & Visual & 94.9 & 0.244 & 0.094 & 0.142 & 0.070 & 0.394 & 0.259 & 0.067 & 0.344 \\
\addlinespace[2pt]
GPT-5.5 (medium) & Textual & 96.9 & 0.286 & 0.084 & 0.162 & 0.087 & \textbf{0.391} & 0.294 & 0.060 & 0.353 \\
GPT-5.5 (medium) & Visual & 96.5 & 0.283 & 0.082 & 0.171 & 0.096 & \textbf{0.400} & 0.286 & 0.052 & 0.366 \\
\addlinespace[2pt]
GPT-5.5 (high) & Textual & 95.4 & 0.294 & 0.072 & 0.174 & 0.099 & 0.383 & 0.310 & 0.060 & 0.367 \\
GPT-5.5 (high) & Visual & 97.6 & 0.301 & 0.075 & 0.188 & 0.098 & 0.389 & 0.291 & 0.053 & 0.387 \\
\addlinespace[2pt]
GPT-5.5 (xhigh) & Textual & 95.8 & 0.304 & 0.072 & 0.192 & 0.113 & 0.367 & 0.325 & 0.063 & 0.388 \\
GPT-5.5 (xhigh) & Visual & 96.4 & 0.303 & 0.067 & 0.199 & 0.112 & 0.384 & 0.310 & 0.055 & 0.391 \\
\addlinespace[2pt]
GPT-5.6-Sol (low) & Textual & 95.3 & 0.277 & 0.089 & 0.155 & 0.084 & 0.378 & 0.281 & 0.057 & 0.375 \\
GPT-5.6-Sol (low) & Visual & 95.4 & 0.279 & 0.084 & 0.164 & 0.084 & 0.385 & 0.279 & \textbf{0.047} & 0.396 \\
\addlinespace[2pt]
GPT-5.6-Sol (medium) & Textual & 97.8 & 0.295 & 0.078 & 0.182 & 0.105 & 0.378 & 0.312 & 0.052 & 0.403 \\
GPT-5.6-Sol (medium) & Visual & 94.4 & 0.293 & 0.078 & 0.181 & 0.110 & 0.390 & 0.297 & 0.050 & 0.422 \\
\addlinespace[2pt]
GPT-5.6-Sol (high) & Textual & 94.2 & 0.312 & 0.067 & 0.189 & 0.120 & 0.385 & 0.330 & \textbf{0.050} & 0.428 \\
GPT-5.6-Sol (high) & Visual & 94.5 & 0.303 & 0.071 & 0.190 & 0.113 & 0.389 & 0.314 & \textbf{0.047} & 0.443 \\
\addlinespace[2pt]
GPT-5.6-Sol (xhigh) & Textual & 94.4 & 0.342 & 0.060 & 0.227 & 0.169 & 0.371 & 0.353 & 0.073 & 0.452 \\
GPT-5.6-Sol (xhigh) & Visual & 94.8 & 0.329 & 0.066 & 0.215 & 0.154 & 0.379 & 0.316 & 0.052 & 0.477 \\
\addlinespace[2pt]
GPT-5.6-Sol (max) & Textual & 94.7 & \textbf{0.344} & \textbf{0.057} & \textbf{0.245} & \textbf{0.178} & 0.390 & \textbf{0.383} & 0.071 & \textbf{0.489} \\
GPT-5.6-Sol (max) & Visual & 95.8 & \textbf{0.345} & \textbf{0.055} & \textbf{0.307} & \textbf{0.183} & \textbf{0.400} & \textbf{0.382} & 0.064 & \textbf{0.512} \\
\midrule
\multicolumn{11}{@{}l}{\textit{Agent: subset of 185 objects}} \\
Kimi-K2.6 (thinking) & Textual & 100.0 & 0.211 & 0.149 & 0.055 & 0.021 & 0.382 & 0.158 & 0.066 & 0.304 \\
Kimi-K2.6 (thinking) & Visual & 100.0 & 0.232 & 0.129 & 0.069 & 0.034 & 0.386 & 0.225 & 0.065 & 0.338 \\
\addlinespace[2pt]
Kimi-K3 (max) & Textual & 100.0 & 0.339 & 0.080 & 0.136 & 0.090 & 0.424 & 0.256 & 0.059 & 0.446 \\
Kimi-K3 (max) & Visual & 100.0 & 0.370 & \textbf{0.069} & 0.187 & 0.149 & 0.435 & 0.343 & 0.047 & 0.508 \\
\addlinespace[2pt]
Claude-Fable-5 (high) & Textual & 100.0 & \textbf{0.352} & \textbf{0.074} & \textbf{0.148} & \textbf{0.100} & \textbf{0.435} & \textbf{0.325} & \textbf{0.052} & \textbf{0.493} \\
Claude-Fable-5 (high) & Visual & 100.0 & \textbf{0.372} & 0.071 & \textbf{0.207} & \textbf{0.168} & \textbf{0.452} & \textbf{0.358} & \textbf{0.043} & \textbf{0.553} \\
\addlinespace[2pt]
GPT-5.6-Sol (xhigh) & Textual & 100.0 & 0.255 & 0.119 & 0.070 & 0.034 & 0.398 & 0.165 & 0.054 & 0.356 \\
GPT-5.6-Sol (xhigh) & Visual & 100.0 & 0.268 & 0.114 & 0.084 & 0.043 & 0.404 & 0.186 & 0.054 & 0.384 \\
\addlinespace[2pt]
GPT-5.6-Sol (max) & Textual & 100.0 & 0.346 & 0.084 & 0.136 & 0.095 & 0.395 & 0.274 & 0.058 & 0.429 \\
GPT-5.6-Sol (max) & Visual & 100.0 & 0.349 & 0.085 & 0.167 & 0.134 & 0.404 & 0.315 & 0.054 & 0.461 \\
\bottomrule
\end{tabular}
\end{table}

%% file: table/category_results.tex
\begin{table}[!htbp]
\centering
\caption{Category-level results on the 185-object agent subset under Visual Part Guidance.
Each cell reports IoU / Part-F1 above Mat. / \(\Delta\mathrm{AUC}\) (all \(\uparrow\)).
Parts gives the mean annotated part count; bold marks the best score per category and metric.}
\label{tab:category-results}
\footnotesize
\setlength{\tabcolsep}{1.5pt}
\renewcommand{\arraystretch}{1.0}
\renewcommand{\tabularxcolumn}[1]{m{#1}}
\newcommand{\pgcatcell}[4]{\shortstack[c]{#1\,/\,#2\\#3\,/\,#4}}
\begin{tabularx}{\linewidth}{@{}>{\raggedright\arraybackslash}m{.20\linewidth}>{\centering\arraybackslash}m{.05\linewidth}*{5}{>{\centering\arraybackslash}X}@{}}
\toprule
Category & Parts & \shortstack{Kimi-K2.6\\(thinking)} & \shortstack{Kimi-K3\\(max)} & \shortstack{Claude-Fable-5\\(high)} & \shortstack{GPT-5.6-Sol\\(xhigh)} & \shortstack{GPT-5.6-Sol\\(max)} \\
\midrule
Furniture & 9.6 & \pgcatcell{0.235}{0.052}{0.417}{0.278} & \pgcatcell{\textbf{0.426}}{0.273}{0.435}{0.428} & \pgcatcell{\textbf{0.426}}{\textbf{0.323}}{\textbf{0.478}}{\textbf{0.465}} & \pgcatcell{0.278}{0.120}{0.414}{0.296} & \pgcatcell{0.421}{0.266}{0.386}{0.439} \\
\addlinespace[2pt]
Vehicles & 35.5 & \pgcatcell{0.278}{0.039}{0.368}{0.167} & \pgcatcell{0.349}{0.071}{0.424}{0.242} & \pgcatcell{\textbf{0.399}}{\textbf{0.130}}{\textbf{0.449}}{\textbf{0.304}} & \pgcatcell{0.283}{0.012}{0.405}{0.112} & \pgcatcell{0.338}{0.034}{0.398}{0.192} \\
\addlinespace[2pt]
\shortstack[l]{Electronics\,\&\\appliances} & 18.5 & \pgcatcell{0.203}{0.008}{0.396}{0.218} & \pgcatcell{\textbf{0.393}}{\textbf{0.113}}{\textbf{0.507}}{\textbf{0.340}} & \pgcatcell{0.317}{0.065}{0.492}{0.278} & \pgcatcell{0.289}{0.020}{0.428}{0.134} & \pgcatcell{0.311}{0.093}{0.462}{0.281} \\
\addlinespace[2pt]
Tools \& equipment & 25.6 & \pgcatcell{0.266}{0.045}{0.362}{0.219} & \pgcatcell{0.354}{0.095}{0.370}{0.389} & \pgcatcell{\textbf{0.370}}{0.141}{0.388}{0.416} & \pgcatcell{0.292}{0.080}{0.360}{0.259} & \pgcatcell{0.356}{\textbf{0.187}}{\textbf{0.390}}{\textbf{0.437}} \\
\addlinespace[2pt]
\shortstack[l]{Architectural\\components} & 11.8 & \pgcatcell{0.314}{0.056}{0.355}{0.253} & \pgcatcell{0.487}{0.267}{0.434}{\textbf{0.366}} & \pgcatcell{0.431}{0.271}{\textbf{0.457}}{0.352} & \pgcatcell{0.458}{0.161}{0.393}{0.268} & \pgcatcell{\textbf{0.501}}{\textbf{0.278}}{0.398}{\textbf{0.366}} \\
\addlinespace[2pt]
Animals & 7.4 & \pgcatcell{0.158}{0.000}{0.387}{0.295} & \pgcatcell{0.184}{0.044}{0.466}{0.280} & \pgcatcell{0.221}{0.008}{0.458}{\textbf{0.300}} & \pgcatcell{0.182}{0.000}{0.416}{0.203} & \pgcatcell{\textbf{0.257}}{\textbf{0.061}}{\textbf{0.468}}{0.255} \\
\addlinespace[2pt]
Household items & 8.0 & \pgcatcell{0.162}{0.000}{0.391}{0.194} & \pgcatcell{\textbf{0.472}}{\textbf{0.208}}{\textbf{0.421}}{0.363} & \pgcatcell{0.350}{0.186}{0.419}{\textbf{0.411}} & \pgcatcell{0.276}{0.006}{0.406}{0.160} & \pgcatcell{0.263}{0.037}{0.407}{0.227} \\
\addlinespace[2pt]
Lighting & 9.7 & \pgcatcell{0.171}{0.055}{0.393}{0.179} & \pgcatcell{0.354}{0.103}{\textbf{0.450}}{0.391} & \pgcatcell{0.345}{\textbf{0.205}}{0.391}{\textbf{0.438}} & \pgcatcell{0.194}{0.013}{0.415}{0.217} & \pgcatcell{\textbf{0.363}}{0.110}{0.397}{0.401} \\
\addlinespace[2pt]
Outdoor \& landscape & 21.9 & \pgcatcell{0.230}{0.055}{0.394}{0.150} & \pgcatcell{\textbf{0.291}}{\textbf{0.182}}{\textbf{0.446}}{0.338} & \pgcatcell{0.262}{0.118}{0.423}{\textbf{0.347}} & \pgcatcell{0.180}{0.033}{0.384}{0.147} & \pgcatcell{0.271}{0.107}{0.391}{0.312} \\
\addlinespace[2pt]
\shortstack[l]{Weapons\,\&\\military} & 28.1 & \pgcatcell{0.191}{0.000}{0.379}{0.150} & \pgcatcell{0.367}{0.072}{0.358}{0.273} & \pgcatcell{\textbf{0.464}}{0.188}{\textbf{0.383}}{\textbf{0.311}} & \pgcatcell{0.186}{0.000}{0.354}{0.115} & \pgcatcell{0.381}{\textbf{0.217}}{0.368}{0.279} \\
\addlinespace[2pt]
Humanoid characters & 8.2 & \pgcatcell{0.192}{0.042}{0.444}{0.196} & \pgcatcell{0.263}{\textbf{0.167}}{0.480}{0.361} & \pgcatcell{\textbf{0.395}}{0.156}{0.487}{\textbf{0.429}} & \pgcatcell{0.219}{0.021}{\textbf{0.514}}{0.163} & \pgcatcell{0.275}{0.021}{0.499}{0.388} \\
\midrule
Other & 29.3 & \pgcatcell{0.221}{0.034}{0.386}{0.250} & \pgcatcell{\textbf{0.370}}{0.166}{0.429}{\textbf{0.364}} & \pgcatcell{\textbf{0.370}}{\textbf{0.170}}{\textbf{0.449}}{0.360} & \pgcatcell{0.248}{0.030}{0.398}{0.183} & \pgcatcell{0.343}{0.155}{0.385}{0.330} \\
\bottomrule
\end{tabularx}
\end{table}

%% file: table/skill_results.tex
\begin{table}[t]
\centering
\caption{Skill comparison under Visual Part Guidance on 185 objects.
The w/o (without skill) baselines match Table~\ref{tab:main-results}; w/ denotes with skill.
CD is in metres; time and tokens are per object.
\(\Delta\) is with minus without skill: a difference of medians for CD and means otherwise, with \(^*\) indicating 10,000-resample paired bootstrap 95\% CIs excluding zero (full CIs in Table~\ref{tab:skill-ci}; token-matched controls and component ablations in Appendix~\ref{sec:appendix-skill}).}
\label{tab:skill-results}
\small
\setlength{\tabcolsep}{.75pt}
\renewcommand{\arraystretch}{1.0}
\begin{tabularx}{\linewidth}{@{}lc
 *{2}{>{\hsize=.94\hsize\linewidth=\hsize\centering\arraybackslash}X}
 *{3}{>{\hsize=.96\hsize\linewidth=\hsize\centering\arraybackslash}X}
 *{3}{>{\hsize=1.14\hsize\linewidth=\hsize\centering\arraybackslash}X}
 *{2}{>{\hsize=.91\hsize\linewidth=\hsize\centering\arraybackslash}X}@{}}
\toprule
\multicolumn{2}{c}{} & \multicolumn{2}{>{\columncolor{objectheader}}c}{\textbf{Object}} & \multicolumn{3}{>{\columncolor{partheader}}c}{\textbf{Part}} & \multicolumn{3}{>{\columncolor{relationheader}}c}{\textbf{Inter-part}} & \multicolumn{2}{>{\columncolor{resourceheader}}c}{\textbf{Resources}} \\
\cmidrule(lr){3-4}\cmidrule(lr){5-7}\cmidrule(lr){8-10}\cmidrule(l){11-12}
\shortstack[l]{Configuration\\\strut} & \shortstack{Skill\\\strut} & \shortstack{IoU\\\(\uparrow\)} & \shortstack{CD\\\(\downarrow\)} & \shortstack{SQ\\\(\uparrow\)} & \shortstack{Part-F1\\\(\uparrow\)} & \shortstack{Mat.\\\(\uparrow\)} & \shortstack{\(\Delta\mathrm{AUC}\)\\\(\uparrow\)} & \shortstack{ExPen\\\(\downarrow\)} & \shortstack{ContactF\\\(\uparrow\)} & \shortstack{Time\\(min)} & \shortstack{Tokens\\(K)} \\
\midrule
Kimi-K3 (max) & w/o & 0.370 & 0.069 & 0.187 & 0.149 & 0.435 & 0.343 & 0.047 & 0.508 & 18.4 & 228.1 \\
 & w/ & 0.392 & 0.068 & 0.211 & 0.175 & 0.438 & 0.354 & 0.043 & 0.532 & 21.2 & 321.8 \\
 & \(\Delta\) & \mbox{+0.022\(^*\)} & \mbox{\makebox[.6em]{\(-\)}0.001} & \mbox{+0.024\(^*\)} & \mbox{+0.026\(^*\)} & \mbox{+0.003} & \mbox{+0.011\(^*\)} & \mbox{\makebox[.6em]{\(-\)}0.004} & \mbox{+0.024\(^*\)} & \mbox{+2.8} & \mbox{+93.7} \\
\addlinespace[3pt]
Claude-Fable-5 (high) & w/o & 0.372 & 0.071 & 0.207 & 0.168 & 0.452 & 0.358 & 0.043 & 0.553 & 12.6 & 260.3  \\
 & w/ & 0.401 & 0.067 & 0.213 & 0.171   & 0.450 & 0.361 & 0.040 & 0.583 & 14.4 & 353.9 \\
 & \(\Delta\) & \mbox{+0.029\(^*\)} & \mbox{\makebox[.6em]{\(-\)}0.004} & \mbox{+0.006} & \mbox{+0.003} & \mbox{\makebox[.6em]{\(-\)}0.002} & \mbox{+0.003} & \mbox{\makebox[.6em]{\(-\)}0.003} & \mbox{+0.030\(^*\)} & \mbox{+1.8} & \mbox{+93.6} \\
\addlinespace[3pt]
GPT-5.6-Sol (max) & w/o & 0.349 & 0.085 & 0.167 & 0.134 & 0.404 & 0.315 & 0.054 & 0.461 & 24.6 & 205.3 \\
 & w/ & 0.354 & 0.077 & 0.175 & 0.136 & 0.421 & 0.332 & 0.063 & 0.489 & 27.1 & 290.5 \\
 & \(\Delta\) & \mbox{+0.005} & \mbox{\makebox[.6em]{\(-\)}0.008\(^*\)} & \mbox{+0.008} & \mbox{+0.002} & \mbox{+0.017\(^*\)} & \mbox{+0.017\(^*\)} & \mbox{+0.009\(^*\)} & \mbox{+0.028\(^*\)} & \mbox{+2.5} & \mbox{+85.2} \\
\bottomrule
\end{tabularx}
\end{table}

%% file: sections/conclusion.tex
\section{Conclusion}

PartGround-Bench evaluates reference-based asset construction on 1,195 annotated objects with supplied part specifications.
Fixed part correspondences and shared alignment support direct checks of component geometry, materials, and relationships in the final scene.
Experiments show different part fidelity despite similar mean whole-object scores.
Stronger reasoning and the modeling skill improve geometry without uniformly improving materials or assembly; skill gains also require more resources.
PartGround supports assessing modeling progress through the fidelity of designated components and their relationships alongside overall geometry.

%% file: sections/statements.tex
\subsection*{AI use statement}
During manuscript preparation, generative AI tools were used solely to polish the writing, including grammar, wording, and readability.
The authors reviewed the AI-assisted edits and take full responsibility for the final manuscript.
The use of VLMs in benchmark construction and reconstruction experiments is described in Sections~\ref{sec:benchmark-data} and~\ref{sec:evaluation}.

\subsection*{Ethics statement}
This work focuses on evaluating and improving part-structured 3D generation.
To the best of our knowledge, it raises no specific ethical concerns beyond those generally associated with machine learning research.

\subsection*{Reproducibility statement}
To support reproducibility, Section~\ref{sec:benchmark} describes the dataset curation and annotation procedures, task inputs, evaluation protocol, and metrics.
Section~\ref{sec:evaluation-setup} specifies the evaluated models, reasoning settings, execution budgets, and score aggregation; Appendix~\ref{sec:appendix-execution} provides execution and prompt details.
Appendix~A provides additional metric implementation details, including sampling procedures, alignment settings, and numerical thresholds, while Appendix~\ref{sec:appendix-skill} documents the multi-agent modeling protocol.
The source code, prompt templates, evaluation scripts (with full CIEDE2000 and symmetric \texttt{contact\_v2} enabled by default), multi-agent skill package, and ground-truth manifests are publicly released at \url{https://github.com/MarjordCpz/PartGround}.

\subsubsection*{Acknowledgments}
This work was supported by the National Natural Science Foundation of China under Grant No.~62276018, and the Fundamental Research Funds for the Central Universities.

%% file: sections/appendix.tex
\section{Additional Metric Definitions}

\subsection{Whole-Object Alignment and Global Measurements}

Evaluation uses the \(Y\)-up coordinate frame of the exported scenes and the reference asset's recorded diagonal \(D\), in metres.
For each scene \(X\in\{P,G\}\), let \(b_X^-\) and \(b_X^+\) be the bounds of the complete object.
We center it horizontally, place its lowest point at \(y=0\), and uniformly scale its diagonal to \(D\):
\[
o_X=\left(\frac{b_{X,x}^-+b_{X,x}^+}{2},\ b_{X,y}^-,\ \frac{b_{X,z}^-+b_{X,z}^+}{2}\right),
\qquad
\mathcal N_X(x)=\frac{D}{\|b_X^+-b_X^-\|_2}(x-o_X).
\]
The target scale is specific to each reference asset, rather than a common unit diagonal across the benchmark.

The complete prediction is then aligned to the reference using a single global rotation and translation, applied unchanged to all predicted parts.
Writing this shared transformation as \(T\), corresponding normalized parts \(P_i\) and \(G_i\) are compared through \(\operatorname{IoU}(T(P_i),G_i)\), with no independently optimized part transformations.
The aligned prediction is also used for global and relational measurements, preserving internal geometry and spatial relationships throughout scoring.
The reference implementation estimates this transformation from 2000 surface samples per object with fixed seeds.
It initializes rigid registration with the identity pose and proper rotations formed by axis permutations and sign choices in both the scene and principal-component frames.
Each initialization is refined by bidirectional nearest-neighbor iterative closest point alignment for at most 30 iterations, stopping when the change in symmetric Chamfer distance is below \(10^{-7}\) times the reference sample bounding-box diagonal.
The lowest-distance candidate, including the unchanged input, supplies the shared transformation; reflection and additional scale fitting are excluded.
This numerical search estimates a global pose without using part correspondences and may remain ambiguous for symmetric shapes.
Because the preceding scale normalization uses axis-aligned bounds, its scale factor can also depend on the object's initial orientation.

Let \(P,Q\) contain 8000 surface samples each, drawn with fixed random seeds.
Chamfer distance sums the two mean nearest-neighbor Euclidean distances:

\[
\operatorname{CD}(P,Q)=\frac{1}{|P|}\sum_{p\in P}\min_{q\in Q}\|p-q\|_2
+\frac{1}{|Q|}\sum_{q\in Q}\min_{p\in P}\|q-p\|_2.
\]

CD is expressed in metres: distances are not squared, divided by two, or further divided by \(D\).
We report the median across objects to limit the influence of extreme distances; this aggregation does not remove dependence on reference-object size.
Geometric F-score uses thresholds of \(0.01D\), \(0.02D\), and \(0.05D\).
Global and in-situ part IoU use surface-sample voxel occupancy with voxel size \(D/64\) and one dilation step, approximating surface-occupancy overlap.
Each matched part pair is compared on a common voxel grid.
Sampling density, resolution, and dilation can affect thin-part measurements.

\subsection{Relative Layout Score}
\label{sec:appendix-layout}

For scene \(X\in\{P,G\}\), let \(c_a^X\) and \(d_a^X\) denote part \(a\)'s surface-sample center and axis-aligned bounding-box diagonal.
Let \(R_a\) estimate the rotation from the centered reference part to its aligned prediction, and let \(\theta(\cdot)\) return a rotation's geodesic angle.
The errors used in Equation~\ref{eq:layout-auc} are
\begin{equation}
\label{eq:layout-errors}
\begin{aligned}
e_t^{ab}&=\frac{\|(c_a^P-c_b^P)-(c_a^G-c_b^G)\|_2}{D},\\
e_s^{ab}&=\left|\ln\frac{d_a^P/d_b^P}{d_a^G/d_b^G}\right|,
\qquad
e_R^{ab}=\theta(R_aR_b^\top).
\end{aligned}
\end{equation}
Each part center is estimated from the mean of 2000 surface samples.
Rotations \(R_a\) are estimated through principal-component initialization followed by ten iterations of iterative closest point alignment.
Initialization selects the minimum-Chamfer candidate among four sign choices that preserve a positive rotation determinant.
These per-part rotation estimates measure orientation discrepancies; they are not applied to the geometry used for IoU scoring.
Eigenvalue-ratio rules exclude unstable rotation components for near-spherical and near-cylindrical parts; not all symmetries are covered.

The truncated aggregation in Equation~\ref{eq:layout-auc} is equivalent to a normalized empirical CDF integral.
For each valid component \(q\), define
\[
F_q(u)=\frac{1}{|\mathcal E_q|}\sum_{(a,b)\in\mathcal E_q}\mathbf{1}[e_q^{ab}\leq u].
\]
Then
\[
A_q=\frac{1}{h_q}\int_0^{h_q}F_q(u)\,du
=\frac{1}{|\mathcal E_q|}\sum_{(a,b)\in\mathcal E_q}
\left[1-\frac{e_q^{ab}}{h_q}\right]_+,
\qquad
\Delta\mathrm{AUC}=\frac{1}{|\mathcal Q|}\sum_{q\in\mathcal Q}A_q.
\]
Thus each valid error component receives equal weight, regardless of its valid pair count.
Translation and scale remain usable when rotation is unstable; the layout score is undefined with fewer than two matched parts.

\subsection{Excess Penetration}
\label{sec:appendix-penetration}

For Equation~\ref{eq:excess-penetration}, let \(V_a^X\) denote the approximate filled voxel occupancy of part \(a\) in scene \(X\), distinct from the surface occupancy used for IoU.
The normalized intersection is
\[
\rho_{ab}^{X}
=\frac{|V_a^X\cap V_b^X|}{\max(1,\min(|V_a^X|,|V_b^X|))}.
\]
All parts within each scene use a common grid.
Voxels have side length \(D/64\); occupancy is constructed from 4000 surface samples per part, one dilation step, and solid filling.
If filling fails or produces a volume exceeding 95\% of the bounding box, occupancy uses two dilations of the surface representation instead.
The denominator of the task average includes every pair of matched parts, including pairs with zero excess overlap.

\subsection{Part Material Fidelity}
\label{sec:appendix-material}

Equation~\ref{eq:part-material} uses matched pairs with usable base-color, roughness, and metallicity attributes on both sides.
For pair \(a\), let \(d_c^a\) denote the CIEDE2000 color difference after converting sRGB base colors to CIELAB under the D65 white point, \(r_a^X\) roughness, and \(\mu_a^X\in[0,1]\) metallicity.
With \(\bar r_a^X=\operatorname{clip}(r_a^X,0.02,1)\), the attribute errors are
\begin{equation}
\label{eq:material-errors}
e_c^a=\min\!\left(\frac{d_c^a}{5},1\right),
\qquad
e_r^a=\min\!\left(\frac{|\log_2(\bar r_a^P/\bar r_a^G)|}{2},1\right),
\qquad
e_\mu^a=|\mu_a^P-\mu_a^G|.
\end{equation}
Color and roughness errors saturate at their respective normalization thresholds.
We use the complete CIEDE2000 definition with unit parametric factors \citep{sharma2005ciede2000}:
\[
d_c^a=\sqrt{
\left(\frac{\Delta L'}{S_L}\right)^2+
\left(\frac{\Delta C'}{S_C}\right)^2+
\left(\frac{\Delta H'}{S_H}\right)^2+
R_T\frac{\Delta C'}{S_C}\frac{\Delta H'}{S_H}}.
\]
The primed differences incorporate the standard chroma and hue corrections, and \(S_L,S_C,S_H,R_T\) are the CIEDE2000 weighting and rotation terms.

Material attributes summarize one representative material per component.
The reference uses the first material name recorded for the part in its manifest.
For the prediction, we prefer a textured material; otherwise, we select the first material with nondefault parameters, falling back to the first material.
Texture-linked reference attributes are resolved from the exported material, preferring the recorded material name.
Textures are downsampled to a maximum side length of 128 pixels, and channel means are multiplied by the corresponding material factors: RGB for base color, green for roughness, and blue for metallicity.
The same texture reduction updates available attributes of textured predictions; prediction attributes that cannot be resolved retain their material factors.
This reduction does not preserve spatial texture patterns.
Extraction may use default material factors, so available attributes do not imply that all material parameters were explicitly assigned.
The primary score weights valid parts equally; the evaluator additionally records a reference-area-weighted average and separate attribute errors.

\subsection{Contact Consistency}
\label{sec:appendix-contact}

Both reference and predicted contact graphs are constructed using identical deterministic surface sampling (\texttt{contact\_v2}).
For each reference part and each semantically matched predicted part, we draw 1,500 surface points using area-weighted triangle selection and uniform within-triangle sampling with random seed zero.
For each distance threshold \(\eta\in H=\{0.0025,0.005,0.01\}\), an undirected edge joins two parts in \(E_G(\eta D)\) or \(E_P(\eta D)\) when the minimum Euclidean distance between their sampled point sets is below \(\eta D\), with predicted edges expressed using the reference part identities.
The evaluator reports
\begin{equation}
\label{eq:contact-consistency}
\operatorname{ContactF\text{-}AUC}
=\frac{1}{|H|}\sum_{\eta\in H}
\frac{2|E_P(\eta D)\cap E_G(\eta D)|}{|E_P(\eta D)|+|E_G(\eta D)|},
\end{equation}
defining the single-threshold edge F1 as \(1.0\) if both \(E_G(\eta D)\) and \(E_P(\eta D)\) are empty at \(\eta=0.0025\) and \(0.0\) if only one is empty.
This is a discrete arithmetic mean of edge F1 scores, rather than a continuous area integral.
It differs from the auxiliary single-threshold contact F1 computed at \(\epsilon_{\mathrm{contact}}=0.005D\).
The full reference edge set remains in the denominator, so edges incident to missing parts contribute false negatives.
Tasks with fewer than five reference edges at \(\epsilon_{\mathrm{contact}}=0.005D\) (\(|E_G(0.005D)|<5\)) are excluded from this measure.
Applying identical 1,500-point surface sampling to both reference and predicted geometry restores reference-as-prediction self-consistency (\(\operatorname{Oracle\ Contact\text{-}F1}@0.005D=1.0000\) and 3-threshold \(\operatorname{Oracle\ ContactF\text{-}AUC}=1.0000\), compared with \(0.7670\) and \(0.7475\) under strided 300-vertex prediction subsampling, or \(0.9343\) when comparing three-threshold surface-sampled predictions against a fixed \(E_G(0.005D)\)), eliminates sensitivity to face-order-preserving vertex-array permutations (standard deviation \(0.0000\) vs.\ \(0.0289\)), and reduces drift under \(4\times\) midpoint subdivision (\(0.0319\) vs.\ \(0.0361\); \(0.0131\) against fixed \(E_G(0.005D)\), reflecting residual finite-sample sensitivity under remeshing).

\clearpage
\section{Additional Evaluation Details}
\label{sec:appendix-evaluation}

\subsection{Execution Settings}
\label{sec:appendix-execution}

Single-call evaluations were conducted from September 19 to 21, 2026, through direct model API requests, without an agent tool loop.
Each response has a configured output allowance of 65,536 tokens and a two-hour request timeout, with no separately configured reasoning-token or task-level total-token budget.
Failed requests are retried up to eight times with exponential backoff; retries do not provide modeling feedback or revise a successfully returned program.
Independent tasks use eight concurrent requests per configuration, six concurrent Blender executions, and sixteen concurrent evaluation processes.

The main agent runs were conducted on September 9--10, 2026, using Claude Code, Codex CLI version 0.147.0, and Kimi Code for the respective model families.
Reasoning settings are those reported in Table~\ref{tab:main-results}.
Each task has a shared two-hour wall-clock limit and no explicit token cap; Codex additionally permits up to thirty minutes of stream inactivity.
Agent tasks are dispatched independently, without a uniform cap on the number of simultaneous tasks.
The visual feedback allowance remains one self-check followed by one correction.

Prompts instantiate the inputs and named-mesh output requirements defined in Section~\ref{sec:benchmark-protocol} for each object.

\subsection{Agent Correspondence Diagnostics}
\label{sec:appendix-agent-diagnostics}

Table~\ref{tab:agent-diagnostics} reports auxiliary diagnostics on the same 185-object agent subset.
With \(k\) matched part names, \(N_P\) predicted parts, and \(N_G\) reference parts, the evaluator computes
\[
\operatorname{NameRecall}=\frac{k}{\max(1,N_G)},
\qquad
\operatorname{RQ}=\frac{2k}{\max(1,N_P+N_G)},
\qquad
\operatorname{PQ}=\operatorname{SQ}\operatorname{RQ}.
\]
Name recall measures the presence of a counterpart for each reference name; RQ also penalizes extra predicted parts.
Neither applies an IoU threshold, so these correspondence diagnostics must not be interpreted as geometric reconstruction accuracy.
PQ is computed within each task before averaging, and its reported mean need not equal the product of the mean SQ and mean RQ.
All configurations complete execution and scoring for 185/185 objects in each input setting.
Several design safeguards and empirical checks mitigate potential model-family bias from VLM-assisted preprocessing. First, whole-object rigid registration searches over axis permutations, sign choices, and principal-component initializations before scoring (Appendix~A.1), mitigating \(90^\circ\) or \(180^\circ\) global front-facing convention differences before part scoring (subject to the symmetry and axis-aligned scale-normalization caveats in Appendix~A.1), while all metrics use deterministic geometric and attribute calculations rather than a VLM judge. Second, as a descriptive check under the released annotations, comparing Textual Part Guidance (where models rely on the human-verified part names alongside material and dimension hints) with Visual Part Guidance (where close-ups and location insets replace those textual hints) in Table~\ref{tab:main-results} shows that Claude-Fable-5 (high) leads in SQ (0.148 Textual, 0.207 Visual) and Part-F1 (0.100 Textual, 0.168 Visual) under both settings, while Kimi-K3 (max) and GPT-5.6-Sol (max) attain identical Textual SQ (0.136) and reverse their relative Part-F1 order between Textual (0.090 vs.\ 0.095) and Visual (0.149 vs.\ 0.134) guidance. Inventory instantiation in Table~\ref{tab:agent-diagnostics} is likewise uniform across all three families (Name Recall of 0.982--0.986 and RQ of 0.966--0.979), and top scores across Tables~\ref{tab:main-results}--\ref{tab:skill-results} are distributed across Kimi, Claude, and GPT.

\input{table/agent_diagnostics}

\subsection{Part-F1 Threshold Sensitivity and Blind Arena Human Evaluation}
\label{sec:appendix-arena}

To examine sensitivity to the \(\tau=0.50\) threshold in Equation~\ref{eq:part-fidelity}, Table~\ref{tab:partf1-thresholds} reports \(\operatorname{PartF1}(\tau)\) across \(\tau\in\{0.10,0.25,0.50,0.75\}\) alongside their four-threshold mean (\(\operatorname{mPart\text{-}F1}\)) and unthresholded \(\operatorname{SQ}\) across all 28 configurations in Table~\ref{tab:main-results}. Under Visual Part Guidance on the 185-object agent subset, all four thresholds, \(\operatorname{mPart\text{-}F1}\), and \(\operatorname{SQ}\) preserve the identical model ranking: Kimi-K2.6 (thinking) \(<\) GPT-5.6-Sol (xhigh) \(<\) GPT-5.6-Sol (max) \(<\) Kimi-K3 (max) \(<\) Claude-Fable-5 (high). For Kimi-K3 (max) and Claude-Fable-5 (high), which achieve nearly identical whole-object IoU (\(0.370\) vs.\ \(0.372\)), the Part-F1 gap in favor of Claude-Fable-5 holds across all thresholds and widens at more permissive thresholds (\(+0.037\) at \(\tau=0.10\) and \(+0.036\) at \(\tau=0.25\), vs.\ \(+0.019\) at \(\tau=0.50\) and \(+0.024\) in \(\operatorname{mPart\text{-}F1}\)).

\begin{table}[htbp]
\centering
\caption{Sensitivity of \(\operatorname{PartF1}(\tau)\) across IoU thresholds \(\tau\in\{0.10,0.25,0.50,0.75\}\) and their arithmetic mean (\(\operatorname{mPart\text{-}F1}\)) alongside whole-object IoU and unthresholded \(\operatorname{SQ}\).}
\label{tab:partf1-thresholds}
\scriptsize
\setlength{\tabcolsep}{3.5pt}
\renewcommand{\arraystretch}{0.98}
\resizebox{\linewidth}{!}{%
\begin{tabular}{@{}lccccccccc@{}}
\toprule
Configuration & Setting & Exec.\ (\%) & IoU & SQ & Part-F1@0.10 & Part-F1@0.25 & Part-F1@0.50 & Part-F1@0.75 & mPart-F1 \\
\midrule
\multicolumn{10}{@{}l}{\textit{Single-call VLM: full benchmark (1,195 objects)}} \\
GPT-5.5 (low) & Textual / Visual & 95.8 / 94.9 & 0.237 / 0.244 & 0.124 / 0.142 & 0.161 / 0.173 & 0.097 / 0.132 & 0.060 / 0.070 & 0.006 / 0.012 & 0.081 / 0.097 \\
GPT-5.5 (medium) & Textual / Visual & 96.9 / 96.5 & 0.286 / 0.283 & 0.162 / 0.171 & 0.156 / 0.186 & 0.114 / 0.142 & 0.087 / 0.096 & 0.006 / 0.011 & 0.091 / 0.109 \\
GPT-5.5 (high) & Textual / Visual & 95.4 / 97.6 & 0.294 / 0.301 & 0.174 / 0.188 & 0.203 / 0.211 & 0.163 / 0.178 & 0.099 / 0.098 & 0.010 / 0.017 & 0.119 / 0.126 \\
GPT-5.5 (xhigh) & Textual / Visual & 95.8 / 96.4 & 0.304 / 0.303 & 0.192 / 0.199 & 0.241 / 0.260 & 0.174 / 0.181 & 0.113 / 0.112 & 0.015 / 0.020 & 0.136 / 0.143 \\
GPT-5.6-Sol (low) & Textual / Visual & 95.3 / 95.4 & 0.277 / 0.279 & 0.155 / 0.164 & 0.189 / 0.208 & 0.153 / 0.159 & 0.084 / 0.084 & 0.006 / 0.008 & 0.108 / 0.115 \\
GPT-5.6-Sol (medium) & Textual / Visual & 97.8 / 94.4 & 0.295 / 0.293 & 0.182 / 0.181 & 0.183 / 0.233 & 0.148 / 0.166 & 0.105 / 0.110 & 0.006 / 0.014 & 0.111 / 0.131 \\
GPT-5.6-Sol (high) & Textual / Visual & 94.2 / 94.5 & 0.312 / 0.303 & 0.189 / 0.190 & 0.222 / 0.257 & 0.155 / 0.176 & 0.120 / 0.113 & 0.014 / 0.019 & 0.128 / 0.141 \\
GPT-5.6-Sol (xhigh) & Textual / Visual & 94.4 / 94.8 & 0.342 / 0.329 & 0.227 / 0.215 & 0.244 / 0.269 & 0.177 / 0.189 & 0.169 / 0.154 & 0.017 / 0.022 & 0.152 / 0.159 \\
GPT-5.6-Sol (max) & Textual / Visual & 94.7 / 95.8 & \textbf{0.344} / \textbf{0.345} & \textbf{0.245} / \textbf{0.307} & \textbf{0.326} / \textbf{0.387} & \textbf{0.237} / \textbf{0.293} & \textbf{0.178} / \textbf{0.183} & \textbf{0.060} / \textbf{0.076} & \textbf{0.200} / \textbf{0.235} \\
\midrule
\multicolumn{10}{@{}l}{\textit{Agent: subset of 185 objects}} \\
Kimi-K2.6 (thinking) & Textual / Visual & 100.0 / 100.0 & 0.211 / 0.232 & 0.055 / 0.069 & 0.155 / 0.195 & 0.065 / 0.100 & 0.021 / 0.034 & 0.000 / 0.011 & 0.060 / 0.085 \\
Kimi-K3 (max) & Textual / Visual & 100.0 / 100.0 & 0.339 / 0.370 & 0.136 / 0.187 & 0.331 / 0.417 & 0.266 / 0.292 & 0.090 / 0.149 & 0.044 / 0.057 & 0.183 / 0.229 \\
Claude-Fable-5 (high) & Textual / Visual & 100.0 / 100.0 & \textbf{0.352} / \textbf{0.372} & \textbf{0.148} / \textbf{0.207} & \textbf{0.372} / \textbf{0.454} & \textbf{0.287} / \textbf{0.328} & \textbf{0.100} / \textbf{0.168} & \textbf{0.055} / \textbf{0.061} & \textbf{0.204} / \textbf{0.253} \\
GPT-5.6-Sol (xhigh) & Textual / Visual & 100.0 / 100.0 & 0.255 / 0.268 & 0.070 / 0.084 & 0.196 / 0.226 & 0.104 / 0.133 & 0.034 / 0.043 & 0.011 / 0.012 & 0.086 / 0.104 \\
GPT-5.6-Sol (max) & Textual / Visual & 100.0 / 100.0 & 0.346 / 0.349 & 0.136 / 0.167 & 0.312 / 0.370 & 0.232 / 0.255 & 0.095 / 0.134 & 0.046 / 0.055 & 0.171 / 0.204 \\
\bottomrule
\end{tabular}%
}
\end{table}

\begin{figure}[htbp]
\centering
\includegraphics[width=0.96\linewidth]{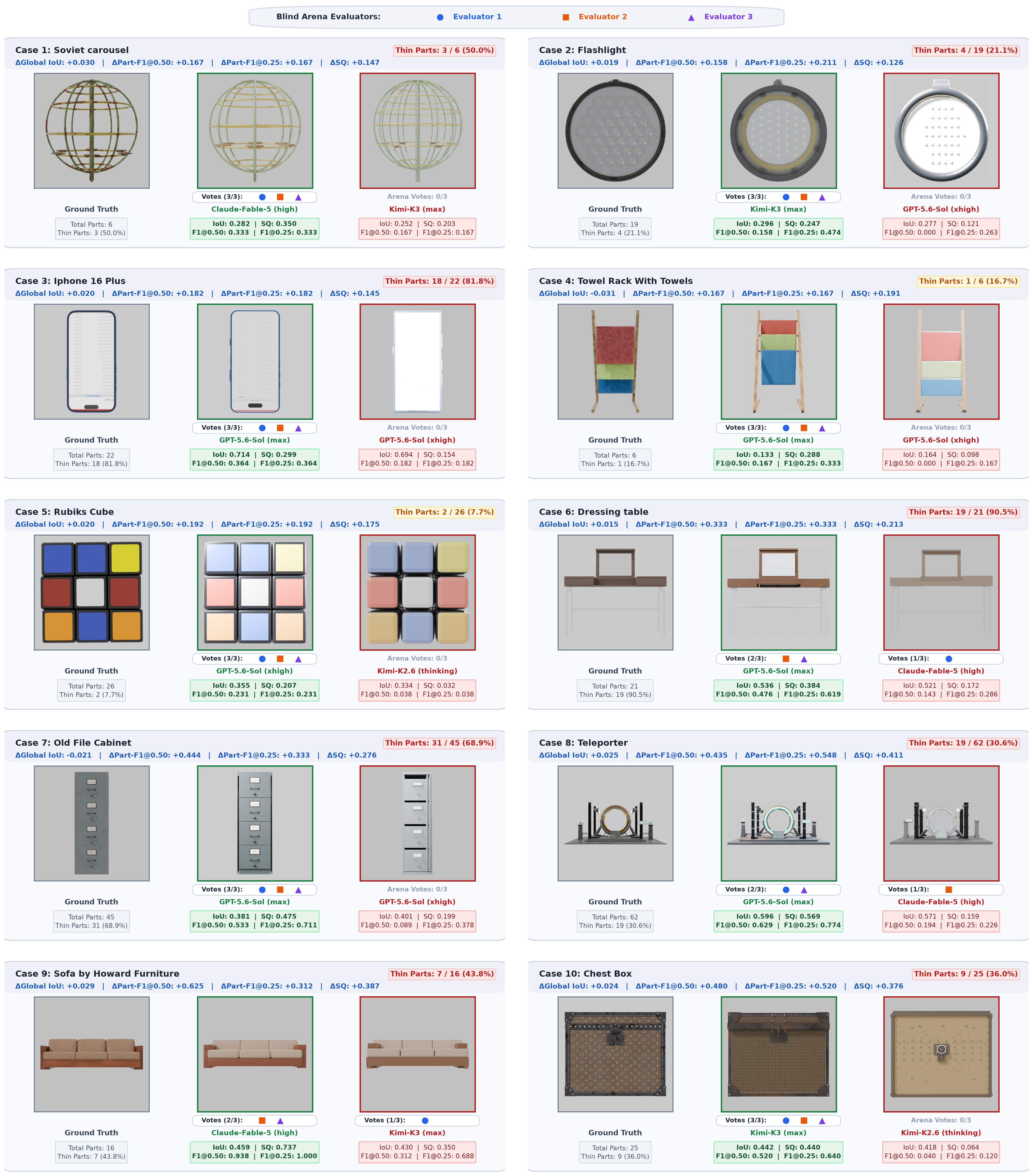}
\caption{\textbf{Blind Arena human evaluation on diagnostic cases with closely matched whole-object IoU (\(|\Delta\operatorname{IoU}|\leq 0.031\)) and abundant thin parts.} Three independent evaluators compare anonymized reconstructions side by side against the ground truth. Majority votes align with \(\operatorname{PartF1}@0.50\), \(\operatorname{PartF1}@0.25\), and \(\operatorname{SQ}\) on all 10 cases (\(27/30\) individual votes), including unanimous \(3:0\) preferences on whole-object IoU inversions (Cases~4 and~7).}
\label{fig:arena-eval}
\end{figure}

We further conduct a blinded Arena human evaluation on 30 diagnostic object pairs sampled across all 12 categories from candidate reconstructions with closely matched whole-object IoU (\(|\Delta\operatorname{IoU}|\leq 0.031\)), comprising 21 concordant near-tied pairs (\(|\Delta\operatorname{IoU}|\in[0.015,0.031]\)) and 9 discordant IoU-inversion pairs (\(\Delta\operatorname{IoU}<0<\Delta\operatorname{PartF1}\)). Defining thin components by bounding-box principal-dimension ratios \(d_{\min}\leq d_{\mathrm{mid}}\leq d_{\max}\) as thin plates (\(d_{\min}/d_{\max}<0.08\)) or slender rods (\(d_{\mathrm{mid}}/d_{\max}<0.12\)), thin parts account for \(45.4\%\) (\(278/612\)) of parts across the 30 objects. For each object, three evaluators with 3D modeling experience compare anonymized model outputs side by side against the ground-truth reference in a blinded Arena interface (30 pairs, 90 individual votes; because the same three evaluators rate each object, we report two-sided exact binomial \(p\)-values on object-level majority votes and report individual-vote counts as descriptive cross-evaluator agreement). Across all 30 diagnostic pairs, majority-vote human preference agrees with \(\operatorname{PartF1}(0.50)\), \(\operatorname{PartF1}(0.25)\), and \(\operatorname{SQ}\) on \(96.7\%\) (\(29/30\), object-level two-sided exact binomial \(p=5.8\times 10^{-8}\)) of objects and \(88.9\%\) (\(80/90\)) of individual votes, compared with \(66.7\%\) (\(20/30\) majority vote) and \(63.3\%\) (\(57/90\) individual votes) for whole-object IoU. On the 9 discordant IoU-inversion pairs (27 votes) where \(\operatorname{PartF1}\) and global IoU make opposite predictions, human evaluators favor the higher-\(\operatorname{PartF1}\) / lower-IoU reconstruction in \(100.0\%\) (\(9/9\), object-level two-sided exact binomial \(p=3.9\times 10^{-3}\)) of majority votes and \(92.6\%\) (\(25/27\)) of individual votes (vs.\ \(0/9\) majority and \(2/27\) individual votes for global IoU). Figure~\ref{fig:arena-eval} illustrates 10 representative examples from this diagnostic sample (\(45.6\%\) thin parts, \(113/248\)), where human majority votes match \(\operatorname{PartF1}\) and \(\operatorname{SQ}\) on \(10/10\) cases (\(90.0\%\), \(27/30\) individual votes; vs.\ \(8/10\) majority and \(21/30\) individual votes for global IoU), including \(3:0\) unanimous votes for the higher-\(\operatorname{PartF1}\) reconstruction on both whole-object IoU inversions (Cases~4 and~7).

\clearpage
\input{sections/appendix_skill}

%% file: table/agent_diagnostics.tex
\begin{table}[htbp]
\centering
\caption{Auxiliary agent diagnostics, averaged over the 185 scored tasks per configuration and setting.
Name recall and RQ measure semantic correspondence; PQ combines correspondence with in-situ overlap.}
\label{tab:agent-diagnostics}
\small
\setlength{\tabcolsep}{8pt}
\renewcommand{\arraystretch}{1.12}
\begin{tabular}{@{}lcrrr@{}}
\toprule
\multicolumn{2}{c}{} & \multicolumn{3}{>{\columncolor{partheader}}c}{\textbf{Part diagnostics}} \\
\cmidrule(l){3-5}
Configuration & Setting & Name recall \(\uparrow\) & RQ \(\uparrow\) & PQ \(\uparrow\) \\
\midrule
Kimi-K2.6 (thinking) & Textual & 0.985 & 0.966 & 0.054 \\
Kimi-K2.6 (thinking) & Visual & 0.983 & 0.967 & 0.068 \\
\addlinespace[2pt]
Kimi-K3 (max) & Textual & 0.982 & 0.972 & 0.135 \\
Kimi-K3 (max) & Visual & 0.985 & 0.976 & 0.185 \\
\addlinespace[2pt]
Claude-Fable-5 (high) & Textual & 0.986 & 0.979 & 0.146 \\
Claude-Fable-5 (high) & Visual & 0.986 & 0.979 & 0.205 \\
\addlinespace[2pt]
GPT-5.6-Sol (xhigh) & Textual & 0.985 & 0.977 & 0.069 \\
GPT-5.6-Sol (xhigh) & Visual & 0.985 & 0.974 & 0.083 \\
\addlinespace[2pt]
GPT-5.6-Sol (max) & Textual & 0.984 & 0.978 & 0.134 \\
GPT-5.6-Sol (max) & Visual & 0.985 & 0.974 & 0.166 \\
\bottomrule
\end{tabular}
\end{table}

%% file: sections/appendix_skill.tex
\section{Multi-Agent Modeling Skill}
\label{sec:appendix-skill}

The \texttt{partground-multi-agent} skill specifies a coordinator, part builders, and a separate visual reviewer for reference-based Blender modeling.
It adapts the planning and separate-review ideas of Procedura~\citep{lin2026procedura} to PartGround's fixed part specification and restricted feedback protocol.
Specifically, our workflow differs from Procedura in four ways: (i) the coordinator enforces the exact ground-truth part-name inventory under static completeness and acyclicity checks rather than inventing or splitting part identities from a self-synthesized image; (ii) disjoint part subsets are dispatched concurrently to parallel builders against a versioned shared coordinate frame without per-part multi-view re-rendering, whereas Procedura generates one part per LLM call with up to 12 rendered views after each part; (iii) render-free programmatic checks preserve intentional design clearances, open structures, and multi-component semantic parts across 12 general asset categories rather than enforcing a closed 12-mate mechanical library or rejecting visible disconnected components spanning \(\geq 1\%\) of the object bounds; and (iv) the entire team shares the baseline cap of at most one whole-object render check and one revision with joint geometry and PBR authoring, rather than running multi-round render-refinement loops followed by post-hoc 4-call painting.
The package contains role instructions, handoff formats, and a plan validator; it relies on the host agent harness for actual delegation and tool execution.
Figure~\ref{fig:skill-workflow} summarizes the workflow, and Table~\ref{tab:skill-results} reports its evaluation across three model configurations.

\subsection{Inputs, Roles, and Shared Plan}

Every role uses only the task-authorized overall views, part names, and textual or visual guidance.
Reference scenes, hidden geometry, and evaluator outputs are excluded from generation and review.
The supplied semantic grouping is preserved: a named part may contain repeated or disconnected geometry, and builders may neither split its scored identity nor merge distinct required names.
For each experimental configuration, all roles use the same model and reasoning setting; any heterogeneous team or fallback is a separate condition.

The coordinator records the object frame, shared dimensions, estimated part bounds, shape features, material intent, and attachment or clearance relationships in a versioned plan.
These estimates come from the visible references rather than ground-truth measurements.
Each part has exactly one builder owner, and construction dependencies determine which assignments can proceed independently.
Tightly coupled or repeated geometry is grouped into a coherent assignment.
The supplied validator checks task identity, exact name coverage, ownership, dependency cycles, and declared worker/review/correction caps against a separately transcribed task contract.
It does not verify geometry or visual accuracy.

\subsection{Construction and Integration}

Builders receive the shared plan, allowed overall views, and their relevant part evidence, and write only to assigned artifact directories.
Each returns local geometry constructors, node materials, interface locations, and the plan revision it consumed.
The coordinator alone writes the assembled program and places each returned part through the shared frame and anchor parameters.
An interface change requires a coordinated plan revision; stale handoffs are rejected rather than silently combined.
The final program includes its generated helper code when external dependencies are prohibited and saves the task-required scene from a clean Blender state.

Permitted non-render checks cover exact mesh names, nonempty geometry, finite coordinates, material bindings, estimated interface consistency, and agreement between the current script and saved scene.
These checks cannot establish reference fidelity.
Openings, intentional gaps, articulated clearances, and multi-piece semantic parts remain permissible; the skill does not require a watertight or single connected solid.
Suspected penetration is assessed against the visible structure, not inferred solely from overlapping bounding boxes.

\subsection{Independent Review and Targeted Correction}

After integration, the coordinator renders the complete object within the task's allowance and sends the preview to a fresh image-capable reviewer context.
The reviewer receives the authorized references, part identities, and necessary plan/code excerpts, but not the builders' self-assessments.
It returns an ordered issue list covering overall shape, in-situ part geometry, placement and contact, and per-part appearance.
Each issue identifies the affected parts, visible evidence, uncertainty, and a bounded correction; it is not a predicted benchmark score.

The coordinator routes the most evident permitted correction to its owner or updates the relevant assembly parameters.
The preview and critique are tied to a code revision, with unrelated edits frozen until the selected correction is applied; a later edit invalidates that critique for further changes.
Under the current protocol, the entire team shares one visual self-check and one correction, so workers cannot introduce private previews or additional review cycles.
After the correction, the object is rebuilt and checked without a second render.
All roles share the two-hour task deadline, with no explicit task-level token cap.

\subsection{Evaluation, Resource Accounting, and Ablation Analysis}

The comparison uses Kimi-K3 (max), Claude-Fable-5 (high), and GPT-5.6-Sol (max), each with and without the skill under Visual Part Guidance on the 185-object agent subset.
Table~\ref{tab:skill-results} reuses the corresponding baseline quality scores from Table~\ref{tab:main-results}.
Both conditions use the same task inputs, model and reasoning settings, and evaluation protocol; the skill adds coordinated part construction and independent review.
Reconstruction metrics use the valid-score aggregation defined in Section~\ref{sec:evaluation-setup}.
The held-out evaluator runs only after generation; its scores are not available to any modeling role.

Wall time spans task initialization through final artifact completion, including integration and retries; parallel worker durations are not summed as elapsed time.
Total tokens sum unique calls across the coordinator, builders, and reviewer, preserving provider usage fields without counting cached tokens twice.
Unavailable usage is recorded as missing rather than zero.

To quantify sampling uncertainty and isolate the effect of coordination from additional token computation, Table~\ref{tab:skill-ablations} reports 10,000-resample object-level paired bootstrap 95\% confidence intervals alongside extended single-agent controls (relaxing closed-loop render-and-revise rounds from 1 up to 3 so per-task mean tokens match the full workflow within \(<1\%\)) and stepwise component ablations across all 185 objects. On Kimi-K3 (max), extending single-agent self-revision to 324.6K mean tokens (Row~A2) yields only \(+0.004\ [-0.005,+0.013]\) in Part-F1 over the baseline (Row~A1), whereas the full workflow (Row~A5, 321.8K tokens) reaches \(0.175\) (\(+0.026\ [+0.012,+0.040]\) vs.\ A1, and \(+0.022\ [+0.008,+0.036]\) over the token-matched control Row~A2, Wilcoxon \(p=0.0031\)), with Shared Planning (A3), Parallel Builders (A4), and Fresh Review (A5) contributing complementary gains in layout \(\Delta\mathrm{AUC}\), Part-F1, and ContactF. On Claude-Fable-5 (high) and GPT-5.6-Sol (max), comparing Row~B5 against Row~B3 shows that subcontracting across isolated Parallel Builders lowers Part-F1 by \(-0.010\ [-0.019,-0.001]\), whereas Lightweight Coordination (Shared Plan + Fresh Review without parallel splitting, Row~B3) saves \(59.7\text{K}\) and \(53.7\text{K}\) tokens relative to Row~B5 and achieves the highest Part-F1 (\(0.181\) and \(0.146\), with differences versus B1 of \(+0.013\ [+0.004,+0.022]\) and \(+0.012\ [+0.003,+0.021]\), respectively) and ContactF (\(0.586\) and \(0.493\)) across all tested variants.

\begin{table}[htbp]
\centering
\caption{Approximately token-matched single-agent controls, component ablations, and 10,000-resample paired bootstrap 95\% CIs of Part-F1 differences relative to single-agent baselines A1/B1 on the 185-object subset under Visual Part Guidance. A star denotes a CI excluding zero relative to B1; \(\mathrm{CI}\ni0\) summarizes an interval containing zero. ContactF reports upgraded symmetric \texttt{contact\_v2} scores; Group A additionally shows historical asymmetric scores in parentheses.}
\label{tab:skill-ablations}
\scriptsize
\setlength{\tabcolsep}{2.2pt}
\renewcommand{\arraystretch}{0.98}
\resizebox{\linewidth}{!}{%
\begin{tabular}{@{}lcccccccccccc@{}}
\toprule
Model \& Variant (185 Objects) & Plan & Par. & Rev. & Time (min) & Tokens (K) & IoU \(\uparrow\) & CD (m) \(\downarrow\) & SQ \(\uparrow\) & Part-F1 \(\uparrow\) (\(\Delta\) 95\% CI) & Mat.\ \(\uparrow\) & \(\Delta\mathrm{AUC}\) \(\uparrow\) & ContactF \(\uparrow\) \\
\midrule
\multicolumn{13}{@{}l}{\textit{Group A: Kimi-K3 (max)}} \\
A1. Single-agent baseline (1 self-check) & \(\times\) & \(\times\) & \(\times\) & 18.4 & 228.1 & 0.370 & 0.069 & 0.187 & 0.149 & 0.435 & 0.343 & 0.508 (0.255) \\
A2. Extended single-agent (\(\leq 3\) rounds) & \(\times\) & \(\times\) & \(\times\) & 23.7 & 324.6 & 0.376 & 0.069 & 0.191 & 0.153 (\([-0.005,+0.013]\)) & 0.437 & 0.345 & 0.513 (0.258) \\
A3. + Shared Plan only & \(\checkmark\) & \(\times\) & \(\times\) & 19.3 & 246.4 & 0.378 & 0.069 & 0.194 & 0.156 (\([-0.002,+0.016]\)) & 0.436 & 0.351 & 0.516 (0.261) \\
A4. + Shared Plan + Parallel Builders & \(\checkmark\) & \(\checkmark\) & \(\times\) & 20.4 & 304.5 & 0.388 & 0.068 & 0.208 & 0.171 (\([+0.009,+0.035]\)) & 0.438 & 0.352 & 0.521 (0.265) \\
A5. Full multi-agent workflow & \(\checkmark\) & \(\checkmark\) & \(\checkmark\) & 21.2 & 321.8 & \textbf{0.392} & \textbf{0.068} & \textbf{0.211} & \textbf{0.175} (\([+0.012,+0.040]\)) & \textbf{0.438} & \textbf{0.354} & \textbf{0.532} (0.276) \\
\midrule
\multicolumn{13}{@{}l}{\textit{Group B: Claude-Fable-5 (high) / GPT-5.6-Sol (max)}} \\
B1. Single-agent baseline (1 self-check) & \(\times\) & \(\times\) & \(\times\) & 12.6/24.6 & 260.3/205.3 & 0.372/0.349 & 0.071/0.085 & 0.207/0.167 & 0.168 / 0.134 & 0.452/0.404 & 0.358/0.315 & 0.553/0.461 \\
B2. Extended single-agent (\(\leq 3\) rounds) & \(\times\) & \(\times\) & \(\times\) & 15.8/29.4 & 351.4/288.7 & 0.384/0.353 & 0.069/0.080 & 0.212/0.173 & 0.173 / 0.138 (CI \(\ni 0\)) & 0.453/0.412 & 0.362/0.324 & 0.564/0.472 \\
B3. Lightweight (Plan + Fresh Review) & \(\checkmark\) & \(\times\) & \(\checkmark\) & 13.5/25.8 & 294.2/236.8 & \textbf{0.404}/\textbf{0.362} & \textbf{0.066}/\textbf{0.075} & \textbf{0.219}/\textbf{0.182} & \textbf{0.181}\(^*\) / \textbf{0.146}\(^*\) & \textbf{0.454}/\textbf{0.422} & \textbf{0.368}/\textbf{0.339} & \textbf{0.586}/\textbf{0.493} \\
B4. Shared Plan + Parallel Builders & \(\checkmark\) & \(\checkmark\) & \(\times\) & 13.8/26.2 & 332.6/271.4 & 0.393/0.348 & 0.069/0.081 & 0.209/0.171 & 0.166 / 0.131 (CI \(\ni 0\)) & 0.449/0.418 & 0.359/0.326 & 0.568/0.474 \\
B5. Full multi-agent workflow & \(\checkmark\) & \(\checkmark\) & \(\checkmark\) & 14.4/27.1 & 353.9/290.5 & 0.401/0.354 & 0.067/0.077 & 0.213/0.175 & 0.171 / 0.136 (CI \(\ni 0\)) & 0.450/0.421 & 0.361/0.332 & 0.583/0.489 \\
\bottomrule
\end{tabular}%
}
\end{table}

Table~\ref{tab:skill-ci} gives all eight metric differences and confidence intervals for the full workflow versus the original single-agent baseline. Each configuration completes all 185 objects; each metric is resampled over its own shared valid paired objects. The reported shared valid counts are 185 for IoU, CD, SQ, Part-F1 and material fidelity, 181 for layout \(\Delta\mathrm{AUC}\) and ExPen (which require at least two matched parts), and 172 for ContactF under the reference-graph criterion \(|E_G(0.005D)|\geq5\). Each of the 10,000 bootstrap samples resamples object pairs jointly with replacement. CD uses the difference between the two condition medians within each resample; the other metrics use differences of means. These intervals quantify across-object sampling uncertainty for a fixed evaluation run, not variation across repeated stochastic generations.

\input{table/skill_ci}

%% file: table/skill_ci.tex
\begin{table}[htbp]
\centering
\caption{Full-workflow minus original single-agent differences and 10,000-resample paired bootstrap 95\% CIs under Visual Part Guidance. Each cell reports the point difference followed by its CI; \(n\) is the shared valid object count. ContactF uses \texttt{contact\_v2}. Positive differences favor the workflow for upward metrics; negative differences favor it for CD and ExPen.}
\label{tab:skill-ci}
\scriptsize
\setlength{\tabcolsep}{3.5pt}
\resizebox{\linewidth}{!}{%
\begin{tabular}{@{}lclll@{}}
\toprule
Metric & \(n\) & Kimi-K3 (max) & Claude-Fable-5 (high) & GPT-5.6-Sol (max) \\
\midrule
IoU \(\uparrow\) & 185 & \(+0.022\ [ +0.010,+0.034]\) & \(+0.029\ [ +0.017,+0.041]\) & \(+0.005\ [ -0.007,+0.017]\) \\
CD (m) \(\downarrow\) & 185 & \(-0.001\ [ -0.006,+0.004]\) & \(-0.004\ [ -0.009,+0.001]\) & \(-0.008\ [ -0.014,-0.002]\) \\
SQ \(\uparrow\) & 185 & \(+0.024\ [ +0.013,+0.035]\) & \(+0.006\ [ -0.004,+0.016]\) & \(+0.008\ [ -0.002,+0.018]\) \\
Part-F1 \(\uparrow\) & 185 & \(+0.026\ [ +0.012,+0.040]\) & \(+0.003\ [ -0.009,+0.015]\) & \(+0.002\ [ -0.011,+0.014]\) \\
Mat.\ \(\uparrow\) & 185 & \(+0.003\ [ -0.005,+0.011]\) & \(-0.002\ [ -0.010,+0.006]\) & \(+0.017\ [ +0.008,+0.026]\) \\
\(\Delta\mathrm{AUC}\) \(\uparrow\) & 181 & \(+0.011\ [ +0.001,+0.021]\) & \(+0.003\ [ -0.006,+0.012]\) & \(+0.017\ [ +0.007,+0.027]\) \\
ExPen \(\downarrow\) & 181 & \(-0.004\ [ -0.009,+0.001]\) & \(-0.003\ [ -0.008,+0.002]\) & \(+0.009\ [ +0.002,+0.016]\) \\
ContactF \(\uparrow\) & 172 & \(+0.024\ [ +0.011,+0.037]\) & \(+0.030\ [ +0.016,+0.044]\) & \(+0.028\ [ +0.014,+0.042]\) \\
\bottomrule
\end{tabular}%
}
\end{table}